%% file: main.tex
\pdfoutput=1

\documentclass[10pt,twocolumn,letterpaper]{article}

\usepackage[pagenumbers]{cvpr}

\input{preamble}

\definecolor{cvprblue}{rgb}{0.21,0.49,0.74}
\usepackage[pagebackref,breaklinks,colorlinks,allcolors=cvprblue]{hyperref}

\def\confName{CVPR}
\def\confYear{2027}

\title{Let the Loop Decide:\\Training-Free Loop-Guided Caching for Looped Diffusion Transformers}

\author{Shangye Song$^1$\quad
Yun Sing Koh$^1$\quad
Xinyu Zhang$^2$\textsuperscript{*}\\
$^1$University of Auckland\quad $^2$Monash University\\
{\small\ttfamily
\{shangye.song,y.koh\}@auckland.ac.nz;\quad
\small\ttfamily
xinyu.zhang3@monash.edu}\\
{\small\url{https://wrecklong.github.io/LoopCache/}}
}

\begin{document}
\twocolumn[{%
\renewcommand\twocolumn[1][]{#1}%
\maketitle
\begin{center}
  \centering
  \vspace{-0.3cm}\includegraphics[width=\textwidth]{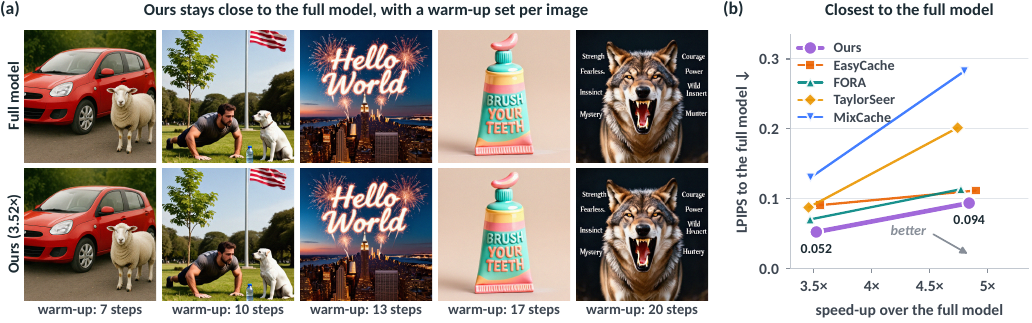}
  \captionof{figure}{\textbf{Our training-free caching method on Looped-DiT~\cite{chng2026looped}.}
  \textbf{(a)}~Images of the full model (top) and of our method at $3.52\times$ (bottom).
  Each image first runs a warm-up of full steps (length below each column), which our method sets per image from the loop update, the change that the shared loop blocks make.
  \textbf{(b)}~LPIPS to the full model over 28,260 images from nine benchmarks, for each method at about $3.5\times$ and $4.8\times$: at both speeds, ours stays the closest to the full model, and PSNR and SSIM agree (\Cref{tab:main}).}
  \label{fig:teaser}
\end{center}%
}]
{\renewcommand{\thefootnote}{\fnsymbol{footnote}}\footnotetext[1]{Corresponding author.}}
\input{sec/0_abstract}
\input{sec/1_intro}
\input{sec/2_related}
\input{sec/3_method}
\input{sec/4_experiments}
\input{sec/5_conclusion}
\input{sec/6_llm_statement}

{%
    \small\par

\input{main.bbl}
}

\clearpage
\input{sec/X_suppl}

\end{document}

%% file: preamble.tex
\usepackage{multirow}
\usepackage{pifont}
\newcommand{\dd}{\mathrm{d}t}
\newcommand{\supp}{supplementary material}

\usepackage{microtype}

\usepackage{colortbl}
\definecolor{oursbg}{RGB}{233,241,250}
\definecolor{tierbg}{gray}{0.94}
\definecolor{ablbg}{gray}{0.92}

\usepackage{algorithm}
\usepackage[noend]{algpseudocode}

\newcommand{\myparagraph}[1]{{\setlength{\parskip}{0.3em} \noindent \textbf {#1}}}
\newcommand{\ours}{LoopCache}

\usepackage{tcolorbox}
\definecolor{obsblue}{RGB}{92,159,209}
\definecolor{obspurple}{RGB}{183,156,212}
\newtcolorbox{obsbox}[1][obsblue]{colframe=#1, colback=#1!10!white, boxrule=0.6pt, arc=2mm,
  left=4pt, right=4pt, top=2pt, bottom=2pt, boxsep=1pt, before skip=5pt, after skip=5pt, fontupper=\small}
\newcommand{\observation}[3][obsblue]{\begin{obsbox}[#1]{\footnotesize\sffamily\bfseries #2}\hspace{0.4em}#3\end{obsbox}}

%% file: sec/0_abstract.tex
\begin{abstract}
Larger diffusion transformers (DiTs) generate higher-quality images at the cost of many more parameters. Looped DiTs avoid this by running a shared group of blocks several times per sampling step.
However, their sampling remains slow, since every step runs the full network, including several passes of the shared blocks.
Training-free caching methods typically reuse cached results after a warm-up of full steps fixed for all prompts, but on Looped-DiT, we find that different images need different numbers of warm-up steps, so a fixed warm-up wastes full steps on some images and is insufficient for others.
We thus propose \textbf{\ours{}}, a training-free caching method that lets the loop decide when caching starts.
Its adaptive warm-up monitors the \emph{loop update}, \ie the total change made by the loop passes, and ends once this update settles.
Compared with the output change monitored by existing methods, the loop update better separates images that need a long warm-up from those that need a short one.
After the warm-up, a drift-corrected velocity cache reuses the velocity on the skipped steps, which is more accurate than the commonly reused residual, and at each refresh applies a correction that adds back the displacement these steps missed.
Neither component requires extra forward passes.
At $3.5\times$ and $4.8\times$ speed-ups, \ours{} generates images closer to the full model's than existing caching methods and keeps over 99\% of the original average score.
\end{abstract}

%% file: sec/1_intro.tex
\begin{figure*}[t]
  \centering
  \includegraphics[width=\textwidth]{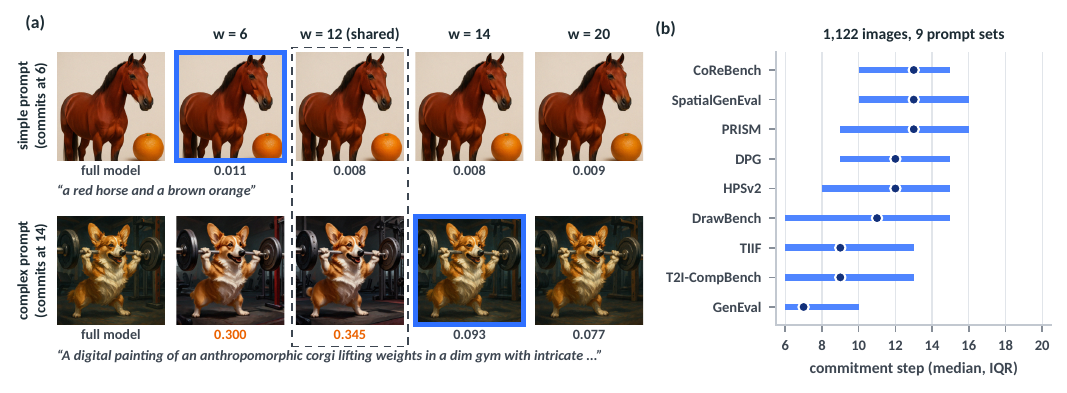}
  \vspace{-0.5cm}
  \caption{\textbf{The warm-up an image needs differs from image to image} (Looped-DiT B/16). \textbf{(a)}~Final images when caching starts after $w$ full steps (our cached phase, $\tau = 0.02$), with their LPIPS to the full model (orange: $>0.1$). Blue frame: the commitment step. The warm-up of 12 steps shared by all images (dashed) is too long for the simple prompt and too short for the complex one. \textbf{(b)}~Commitment step per prompt set, measured with residual reuse at the same $\tau$.}
  \label{fig:need}
  \vspace{-0.4cm}
\end{figure*}

\section{Introduction}
\label{sec:intro}

Diffusion transformers (DiTs)~\cite{peebles2023dit} have become the leading backbone for image generation~\cite{chen2024pixartalpha,esser2024sd3,flux2024,xie2025sana,gao2025seedream3,cai2025hidream,wu2025qwenimage,zimage2025}.
Larger DiTs usually produce higher-quality images~\cite{peebles2023dit,esser2024sd3,flux2024}, but at the cost of many more parameters, \emph{e.g.,} 8B in Stable Diffusion~3 and 12B in FLUX.
More recently, looped DiTs~\cite{chng2026looped,goyal2026elt} share one group of transformer blocks and run it several times within each sampling step, which adds depth without adding parameters.
In this way, Looped-DiT outperforms non-looped DiTs at matched parameters and compute.
However, sampling from both large and looped DiTs remains slow, since each of the tens to hundreds of sampling steps runs the full network, and a looped DiT runs its shared blocks several times in every step.

Many methods have attempted to accelerate DiT sampling.
Step distillation~\cite{salimans2022progressive,song2023consistency} reduces the number of sampling steps and quantization~\cite{li2023qdiffusion} lowers the cost of each step, but both require retraining or calibration.
Caching methods~\cite{selvaraju2024fora,chen2024deltadit,liu2025teacache,zhou2025easycache,ma2025magcache,liu2025taylorseer} require no training: since adjacent sampling steps compute similar features, they save computation by reusing results cached at earlier steps.
Typically, they first compute a \emph{warm-up} of initial steps in full~\cite{selvaraju2024fora,zhou2025easycache,ma2025magcache,liu2025taylorseer}, during which diffusion models form the coarse layout of the image~\cite{choi2022p2,balaji2022ediffi,hertz2023p2p}, and reuse cached results only on the later steps, which mainly refine details.
This warm-up length is usually fixed and shared by all prompts.

In this paper, we focus on accelerating looped DiTs, so that they combine the benefits of high image quality, few parameters, and low sampling cost.
A natural first attempt is to apply existing caching methods to them directly.
However, we find that the warm-up an image needs differs from image to image.
We define the \emph{commitment step}\footnote{The commitment step is measured offline: we run each image with every warm-up length $\{6, \dots, 20\}$, compare each result with the full model's image in LPIPS, and take the length after which this curve flattens (see the \supp). It serves only for analysis, and \ours{} estimates it online during sampling (\Cref{sec:adaptive}).} of an image as the shortest warm-up after which more full steps barely bring the result closer to the full model.
As \Cref{fig:need}(a) shows, simple prompts tend to commit earlier than complex ones.
Across nine benchmarks, the commitment step ranges from 6 to 20 steps over all images, and its median and spread vary both between and within benchmarks (\Cref{fig:need}(b)).
A fixed warm-up therefore wastes full steps on images that commit early, or is too short for those that commit late.

To address this, we introduce \textbf{\ours{}}, a training-free caching method that lets the loop of a looped DiT decide when caching starts.
Specifically, its \emph{loop-guided adaptive warm-up} keeps each image in full steps until it reaches its commitment step, estimated from the \emph{loop update}, \ie the total change that the loop passes make to the image tokens.
The loop update tends to keep changing while the image layout is still forming, and to settle once the image has committed.
An alternative is the \emph{output change}, \ie the change of the predicted velocity monitored by output-based methods~\cite{liu2025teacache,zhou2025easycache,wei2025mixcache}, but we find that it barely separates images that commit late from those that commit early, whereas the loop update separates them better at every step (\Cref{fig:signal}).
By ending the warm-up once the loop update settles, \ours{} gives fewer full steps to images that commit early and more to those that commit late, at no extra cost, since every full step already computes the loop update.

After the warm-up, \ours{} also speeds up the remaining steps by reusing cached results.
A straightforward choice is \emph{residual reuse}~\cite{zhou2025easycache,ma2025magcache,bu2026dicache}, which adds the residual (output minus input) cached at the last full step to the input of each skipped step.
We find that it drifts quickly from the full model as more steps are skipped (\Cref{fig:reuse}), because it adds to the cached velocity the distance that the image has moved since the last full step.
Reusing the \emph{velocity} itself avoids this error, but it still misses how the velocity changes over the skipped steps, and these misses accumulate along the sampling trajectory.
We therefore propose a \emph{drift-corrected velocity cache}, which reuses the velocity on the skipped steps and, at each refresh, adds back the displacement that they missed for correction.
Since this displacement is estimated from the velocities at both ends of the skipped steps, the correction also requires no extra forward pass.

We evaluate \ours{} on Looped-DiT~\cite{chng2026looped} with 28,260 images from nine text-to-image benchmarks.
At $3.5\times$ and $4.8\times$, it keeps over 99\% of the full model's average benchmark score, the highest among compared methods, and stays the closest to the full model in LPIPS, SSIM and PSNR (\Cref{fig:teaser}, \Cref{tab:main}).
In summary, our contributions are:
\begin{itemize}%
  \item We show that on looped DiTs, the warm-up an image needs varies widely, so a fixed warm-up wastes full steps on some images and is too short for others.
  \item We propose \ours{}, a training-free caching method that adapts each image's warm-up to its commitment step, estimated from the loop update, and accelerates the remaining steps with a drift-corrected velocity cache.
  \item At $3.5\times$ and $4.8\times$, \ours{} keeps over 99\% of the full model's benchmark score and yields images closer to the full model's than other caching methods.
\end{itemize}

%% file: sec/2_related.tex
\section{Related Work}
\label{sec:related}

\myparagraph{Training-free caching methods.}
Adjacent sampling steps of a diffusion model compute similar features, so caching methods reuse features from earlier steps instead of recomputing them.
For U-Nets, DeepCache~\cite{ma2024deepcache} reuses the high-level features, and block caching~\cite{wimbauer2024blockcache} schedules the reuse of each block from how much its output changes.
For DiTs, FORA~\cite{selvaraju2024fora} reuses the attention and MLP outputs of every block for a fixed number of steps, $\Delta$-DiT~\cite{chen2024deltadit} caches the feature offsets of block ranges, ToCa~\cite{zou2025toca} chooses which tokens to recompute, Learning-to-Cache~\cite{ma2024l2c} trains a router that skips layers, and TaylorSeer~\cite{liu2025taylorseer} forecasts features with a Taylor expansion over steps.
Adaptive caches skip whole steps until an estimate of the output change since the last full step becomes too large: TeaCache~\cite{liu2025teacache} computes it from the timestep-modulated input, EasyCache~\cite{zhou2025easycache} predicts it from the input change and the output-to-input change ratio of the last two full steps, MagCache~\cite{ma2025magcache} derives it from the magnitude ratios of successive residuals, calibrated on a single sample, and DiCache~\cite{bu2026dicache} tracks it with a shallow-layer online probe.
Interval-based caches compute the first steps in full to initialize the cache~\cite{selvaraju2024fora,liu2025taylorseer}, and adaptive caches add a warm-up of fixed length~\cite{zhou2025easycache,ma2025magcache}; MixCache~\cite{wei2025mixcache} instead ends each sample's warm-up once its output change falls below a profiled threshold.
On Looped-DiT, a warm-up ended on the output change brings almost no gain over a fixed one (\Cref{sec:signals}), so we end it on the loop update.
After the warm-up, we keep EasyCache's refresh rule but reuse the velocity instead of a residual and add a correction computed in hindsight from both ends of the skipped run rather than forecast.\looseness=-1

\myparagraph{Looped diffusion transformers.}
Looped transformers apply a shared group of blocks several times, which adds depth without adding parameters.
Universal Transformers~\cite{dehghani2019universal} and ALBERT~\cite{lan2020albert} share weights across depth, and loops can execute iterative algorithms, learn in context~\cite{giannou2023looped,yang2024looped} and replace explicit chains of thought~\cite{saunshi2025reasoning,geiping2025recurrent}.
Relaxed Recursive Transformers~\cite{bae2025relaxed} convert pretrained language models to shared depth, and Mixture-of-Recursions~\cite{bae2025mor} chooses the depth per token.
In diffusion, FPDM~\cite{bai2024fpdm} solves a fixed-point layer in each step, starting from the previous step's solution, and RIN~\cite{jabri2023rin} carries its latent tokens across steps.
ELT~\cite{goyal2026elt} loops MaskGIT and DiT blocks and distils the intermediate loops so that the loop count can vary at inference.
Looped-DiT~\cite{chng2026looped} brings looping to text-to-image generation: its shared middle blocks run several times per step, and it outperforms non-looped baselines at matched parameters and compute.
Efficiency work on looped models adapts the number of loops, with a learned halting unit~\cite{graves2016act} or a training-free exit once outputs or hidden states stop changing~\cite{geiping2025recurrent,lee2026loopmdm}, and FPDM moves iterations between timesteps~\cite{bai2024fpdm}.
We keep all loops and instead read, across sampling steps, how much the loop update still changes, as a proxy for when caching may start.\looseness=-1

%% file: sec/3_method.tex
\begin{figure*}[t]
  \centering
  \includegraphics[width=\textwidth]{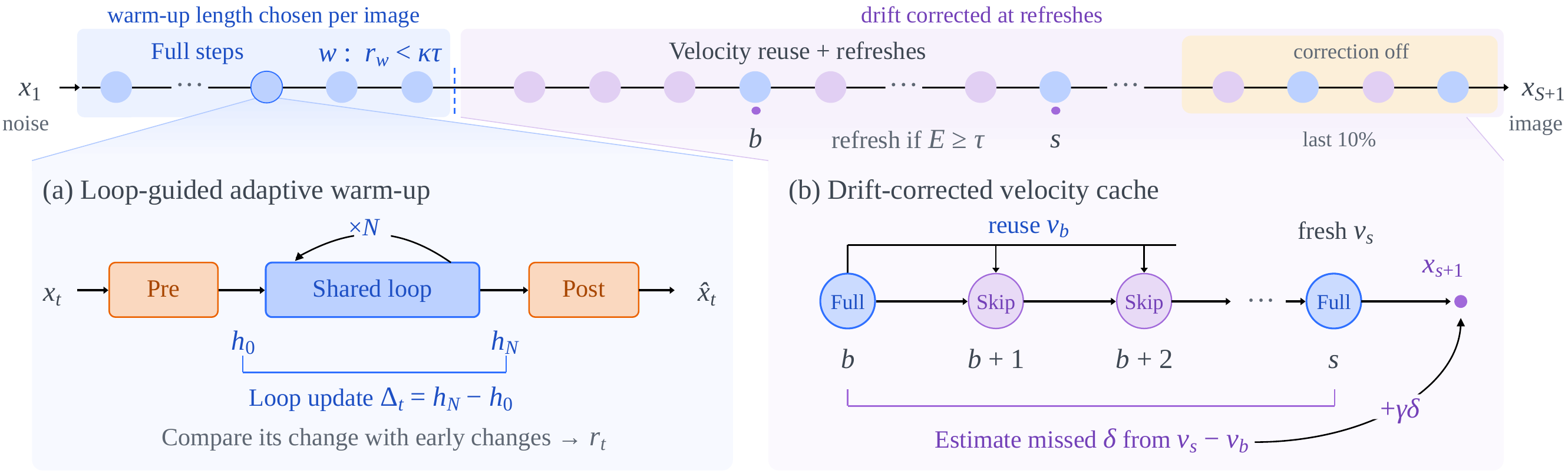}
  \caption{\textbf{Overview.}
  \emph{Top:} sampling one image (schematic). Full steps (blue) run until step $w$, where the loop update has settled ($r_w < \kappa\tau$); afterwards, skipped steps (purple) reuse the cached velocity, a run-time rule decides when to refresh ($E \geq \tau$), and the correction is off in the last 10\% of steps.
  \textbf{(a)}~At every full step, the loop update $\Delta_t = h_N - h_0$ is read from the conditional branch, and the warm-up ends once its change relative to the image's early change, $r_t$, falls below $\kappa\tau$.
  \textbf{(b)}~Skipped steps reuse $v_b$, and each refresh adds $\gamma\delta$, the displacement that the skipped steps missed, estimated from $v_s - v_b$ (\cref{eq:update}).}
  \label{fig:overview}
\end{figure*}

\section{Method: \ours{}}
\label{sec:method}

\subsection{Preliminary}
\label{sec:prelim}

\myparagraph{Looped-DiT.}
Looped-DiT~\cite{chng2026looped} generates an image by integrating a flow~\cite{lipman2023flow,liu2023rectified} from noise at time 0 to data at time 1 with $S = 100$ Euler steps of size $\dd = 1/S$.
Step $t = 1, \dots, S$ takes the current image $x_t$ at time $(t-1)\,\dd$, predicts the clean image $\hat x_t$ and moves along the velocity $v_t$,
\begin{equation}
  x_{t+1} = x_t + \dd\, v_t, \qquad v_t = \frac{\hat x_t - x_t}{1 - (t-1)\,\dd} .
  \label{eq:euler}
\end{equation}
Each forward pass runs 6 \emph{pre-loop} blocks ($\operatorname{Pre}$), a group of 5 \emph{loop} blocks with shared weights ($\operatorname{Loop}$), applied $N = 4$ times, and 6 \emph{post-loop} blocks ($\operatorname{Post}$), as follows:
\begin{equation}
  h_0 = \operatorname{Pre}(x_t),\;\; h_r = \operatorname{Loop}(h_{r-1}),\;\; \hat x_t = \operatorname{Post}(h_N),
  \label{eq:loop}
\end{equation}
where $h_r$ ($r = 1, \dots, N$) is the hidden state of the tokens after the $r$-th loop pass.
Deep supervision~\cite{chng2026looped} decodes every $h_r$ with $\operatorname{Post}$ and supervises it against the same clean image, so the loop passes progressively refine a single prediction.
Since classifier-free guidance~\cite{ho2022cfg} combines the velocities of a conditional and an unconditional branch, each step runs two forward passes, \ie $2\,(6 + 5N + 6) = 64$ blocks, and the total sampling runs $64\,S = 6{,}400$ blocks in Looped-DiT.

\myparagraph{Step-level caching.}
A step-level cache~\cite{liu2025teacache,zhou2025easycache,wei2025mixcache} performs full computation only on some steps (\emph{full} steps) and reuses the result of the last full step $b$ on the others, until the cache decides to \emph{refresh}, \ie to perform full computation again.
EasyCache~\cite{zhou2025easycache} makes this decision at run time.
After a \emph{warm-up} of $w$ full steps, it estimates the change rate of the output (here the velocity) at each step from its input change and sums these rates into an \emph{accumulated stability indicator} $E$, which is reset to 0 at every full step.
A refresh is triggered once $E$ reaches a tolerance threshold $\tau$,
\begin{equation}
  E \leftarrow E + k\,\frac{\|x_t - x_{t-1}\|_1}{\|v_b\|_1}, \qquad \operatorname{refresh} \text{~if~} E \ge \tau ,
  \label{eq:easy}
\end{equation}
where $v_b$ is the velocity cached at the last full step $b$, $k = \|v_b - v_{b'}\|_1 / \|x_b - x_{b'}\|_1$ is the relative transformation rate between $b$ and the full step $b'$ ($b' < b$), and $\|\cdot\|_1$ is the $\ell_1$ norm.
While $E < \tau$, step $t$ is skipped, and its velocity is estimated by adding the transformation vector, \ie the residual $v_b - x_b$, to its input, which we call \emph{residual reuse}:
\begin{equation}
  v_t \approx x_t + (v_b - x_b) = v_b + (x_t - x_b) .
  \label{eq:residual}
\end{equation}
Like other caching methods~\cite{selvaraju2024fora,liu2025teacache,ma2025magcache,liu2025taylorseer,bu2026dicache}, this scheme has two fixed, predefined design choices: i) a fixed warm-up length shared by all prompts, and ii) residual reuse on the skipped steps.
Our \ours{} revisits and improves both.

\subsection{Overview of \ours{}}
\label{sec:framework}
\Cref{fig:overview} shows an overview of \ours{}, which keeps the refresh rule of \cref{eq:easy}.
The \emph{loop-guided adaptive warm-up} (\Cref{sec:adaptive}) replaces the fixed warm-up length: it computes every step in full until the loop update of the image settles, so that each image gets the warm-up it needs.
The \emph{drift-corrected velocity cache} (\Cref{sec:cached}) replaces residual reuse: the skipped steps reuse the velocity, and each refresh adds back the displacement they missed.
Both components add no forward passes, and the tolerance $\tau$ controls both.

\subsection{Loop-guided adaptive warm-up}
\label{sec:adaptive}
To study the fixed warm-up, we apply the cache of \Cref{sec:prelim} to Looped-DiT.
This leads to two observations, based on which we propose the loop-guided adaptive warm-up.

\observation{Observation \ding{182}.}{The warm-up an image needs varies widely.}
\noindent A fixed warm-up assumes all images commit to their layout after about the same number of steps.
To test this, we measure the commitment step (\Cref{sec:intro}) of 1,122 benchmark images: we start caching after warm-ups of $w = 6, 7, \dots, 20$ full steps and compare each result with the full model's image in LPIPS.
As \Cref{fig:need}(b) shows, the commitment step spans the whole tested range and differs between and within prompt sets, so no single warm-up length suits all images.
The warm-up should therefore end adaptively for each image, which requires a signal that shows during sampling, without extra forward passes, whether it has committed.

\begin{figure*}[t]
  \centering
  \begin{minipage}[t]{0.322\textwidth}
    \vspace{0pt}\centering
    \parbox[b][0.606\linewidth][b]{\linewidth}{\centering\includegraphics[width=\linewidth]{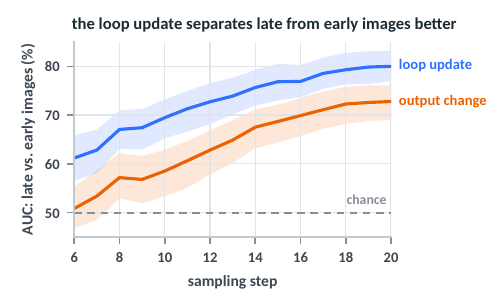}}
    \caption{\textbf{Choosing the signal.} How well each signal tells images that commit late (step 14 or later) from those that commit early (by step 7): the share of (late, early) pairs in which the late image changes more, \ie the AUC (50\%: chance; bands: 95\% CI).}
    \label{fig:signal}
  \end{minipage}\hfill
  \begin{minipage}[t]{0.322\textwidth}
    \vspace{0pt}\centering
    \parbox[b][0.606\linewidth][b]{\linewidth}{\centering\includegraphics[width=\linewidth]{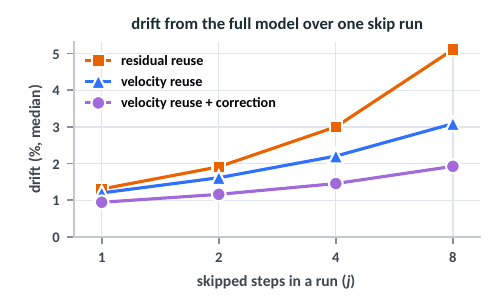}}
    \caption{\textbf{Drift over one skip run.} After a full step at $b$, $j$ skipped steps and a refresh, how far each rule ends up from the full model, relative to the full model's displacement over the run (median over runs starting at steps 21--81 of its sampling; $\gamma = 0.7$).}
    \label{fig:reuse}
  \end{minipage}\hfill
  \begin{minipage}[t]{0.322\textwidth}
    \vspace{0pt}\centering
    \parbox[b][0.606\linewidth][b]{\linewidth}{\centering\includegraphics[width=\linewidth]{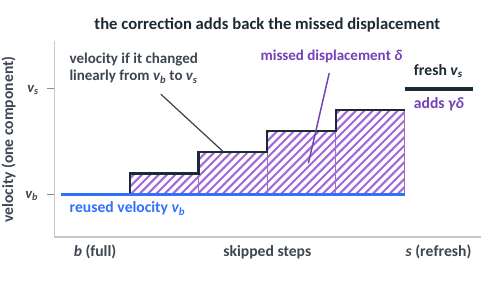}}
    \caption{\textbf{Correction at refresh}, for one velocity component. If the velocity changes linearly from $v_b$ at the last full step $b$ to $v_s$ at the refresh step $s$, the reused velocity $v_b$ misses $\delta$ (hatched, \cref{eq:corr}); the refresh adds $\gamma\delta$ (\cref{eq:update}) without an extra forward pass.}
    \label{fig:correction}
  \end{minipage}
\end{figure*}

\observation{Observation \ding{183}.}{The loop update tells which images are still forming better than the output change.}
\noindent Observation~\ding{182} calls for a signal that tells when the warm-up of each image can end.
Every full step already provides two candidates in its conditional branch.
One is the \emph{output change}, \ie the relative change of the predicted velocity $v^c_t$ between consecutive full steps, which output-based methods monitor~\cite{liu2025teacache,zhou2025easycache,wei2025mixcache}.
The other is the change of the \emph{loop update} $\Delta_t = h_N - h_0$, \ie the total change made by the $N$ loop passes.
Because the size of these changes differs from image to image, we normalize each signal by its mean early in sampling, written for the loop update as:
\begin{equation}
  r_t = \frac{d_t}{\frac{1}{4}\sum_{i=2}^{5} d_i} , \qquad d_t = \frac{\|\Delta_t - \Delta_{t-1}\|_2}{\|\Delta_t\|_2} ,
  \label{eq:ratio}
\end{equation}
\ie the change at step $t$ divided by its mean over steps 2--5 (step 1 has no predecessor).
For a fair comparison, the output change is normalized in the same way.
A useful signal should keep changing more in images that are still forming than in those that have committed.
\Cref{fig:signal} measures this for each signal as the share of (late, early) image pairs in which the late-committing image has the larger normalized change (AUC).
At steps 6--8, where a warm-up can first end, the AUC of the output change is close to chance, \ie it barely separates late-committing images from early ones, whereas the loop update has a higher AUC at every step.
The underlying reason is that all passes refine the same prediction, so the loop update shows how much the network still revises it.
We thus end the warm-up on the loop update as below.

\myparagraph{Loop-guided adaptive warm-up.}
\label{sec:gate}
The warm-up of an image ends after step $w$, our online estimate of its commitment step, \ie the first step $t$ whose $r_t$ (\cref{eq:ratio}) satisfies
\begin{equation}
  r_t < \kappa\,\tau ,
  \label{eq:gate}
\end{equation}
where $\tau$ is the tolerance threshold of \cref{eq:easy}, the constant $\kappa$ scales it to the range of $r_t$, and $t$ ranges from $w_{\min}$ to $w_{\max}$, the earliest and latest steps at which the warm-up may end.
If no such step occurs, the warm-up ends at $w = t = w_{\max}$.
A larger $\kappa$ ends the warm-up earlier, which saves full steps but lowers fidelity, and a smaller $\kappa$ does the opposite.
We fix $\kappa$ for all speeds instead of tuning a separate warm-up threshold for each, so $\tau$ alone sets the speed: a larger $\tau$ lets the cached steps skip more and ends the warm-up earlier.
When every signal uses this rule at the same speed, the loop update brings the images closest to the full model (\cref{sec:signals}).

\subsection{Drift-corrected velocity cache}
\label{sec:cached}

The adaptive warm-up decides when warm-up ends and caching starts, but not how the skipped steps are computed afterwards.
To study this, we again apply the cache of \cref{sec:prelim} to Looped-DiT, which leads to the following observation.

\observation[obspurple]{Observation \ding{184}.}{Residual reuse makes the skipped steps drift from the full model, whereas velocity reuse drifts less.}
\noindent On the full model's trajectories, residual reuse (\cref{eq:residual}) drifts quickly from the full model as more steps are skipped, while only reusing the velocity itself drifts less but still increasingly (\Cref{fig:reuse}).
We therefore replace residual reuse with velocity reuse and correct the remaining error at each refresh.

\myparagraph{Reusing the velocity.}
Let $b$ be the last full step and $s = b + L$ the next refresh, so that the $L-1$ steps in between are skipped.
We write each skipped step as $t = b + j$, where $j = 1, \dots, L-1$ is its offset from $b$.
Instead of \cref{eq:residual}, these steps reuse the cached velocity itself (\emph{velocity reuse}):
\begin{equation}
  v_t \approx v_b .
  \label{eq:velocity}
\end{equation}
This is exact if the predicted clean image does not change over these steps: in \cref{eq:euler}, the velocity is the remaining distance to the clean image divided by the remaining time, and each step shrinks both by the same factor.
Residual reuse instead adds the distance moved since step $b$, about $j$ steps of $\dd\, v_b$, \ie $x_t - x_b \approx j\,\dd\, v_b$.
It thus uses $v_t \approx v_b + j\,\dd\, v_b = (1 + j\,\dd)\, v_b$, a velocity $j\%$ too large after $j$ skipped steps since $\dd = 0.01$. The more steps are skipped, the larger this overshoot, which is why residual reuse drifts faster in \Cref{fig:reuse}.
In practice, however, the predicted clean image still changes slightly over these steps, so the true velocity moves away from $v_b$ and each skipped step misses a small part of the displacement.
These misses add up and cannot be detected without a forward pass, so we correct them at the next refresh, the first step that computes the velocity again.

\begin{table*}[t]
\centering
\caption{\textbf{Main results on the full benchmarks}.
Speed: latency of the full model / latency of the method; Latency: seconds per image on one H200; $>$0.3: share of images that became a different picture; TIIF$_\text{inst}$: TIIF-Bench's non-text prompts; TIIF$_\text{text}$: OCR recall on its text prompts; Avg.: mean of the eight scores; IR: ImageReward; HPS: HPSv2.1.
\textbf{Bold}: best method of each tier.}
\label{tab:main}
\setlength{\tabcolsep}{4pt}
\renewcommand{\arraystretch}{1.12}
\resizebox{\textwidth}{!}{%
\begin{tabular}{l cc cccc ccccccccc cc}
\toprule
\multirow{2}{*}{Method} & \multirow{2}{*}{Speed} & \multirow{2}{*}{Latency} & \multicolumn{4}{c}{Fidelity to the full model} & \multicolumn{9}{c}{Benchmark score $\uparrow$} & \multicolumn{2}{c}{Preference $\uparrow$} \\
\cmidrule(lr){4-7} \cmidrule(lr){8-16} \cmidrule(l){17-18}
 & & & LPIPS$\downarrow$ & SSIM$\uparrow$ & PSNR$\uparrow$ & $>$0.3$\downarrow$ & GenEval & DPG & T2I-Comp & TIIF$_\text{inst}$ & TIIF$_\text{text}$ & SpatialGE & PRISM & CoReBench & Avg. & IR & HPS \\
\midrule
Full model & 1.00$\times$ & 5.53\,s & -- & -- & -- & -- & 86.95 & 86.93 & 74.53 & 79.00 & 77.03 & 44.00 & 57.61 & 51.63 & 69.71 & 1.168 & 0.299 \\
\midrule
\rowcolor{tierbg}\multicolumn{18}{l}{\textit{Speed-up $\approx 3.5\times$}} \\
EasyCache~\cite{zhou2025easycache} & 3.56$\times$ & 1.55\,s & 0.091 & 0.912 & 27.82 & 0.2\% & 86.95 & 86.14 & 72.94 & 78.86 & 75.79 & 43.28 & 57.11 & 50.97 & 69.01 & 1.138 & 0.295 \\
FORA~\cite{selvaraju2024fora} & 3.47$\times$ & 1.59\,s & 0.070 & 0.923 & 27.60 & 0.2\% & 86.76 & 86.76 & 74.39 & 78.20 & 74.61 & \textbf{43.67} & 56.93 & 51.39 & 69.09 & 1.153 & \textbf{0.299} \\
TaylorSeer~\cite{liu2025taylorseer} & 3.46$\times$ & 1.60\,s & 0.087 & 0.908 & 26.75 & 1.8\% & \textbf{86.97} & \textbf{86.86} & \textbf{74.44} & 78.91 & 73.62 & 43.35 & \textbf{58.06} & \textbf{51.59} & 69.23 & \textbf{1.160} & 0.298 \\
MixCache~\cite{wei2025mixcache} & 3.47$\times$ & 1.59\,s & 0.130 & 0.886 & 24.45 & 2.5\% & 86.30 & 86.01 & 73.73 & 78.71 & 74.11 & 42.80 & 57.00 & 50.80 & 68.68 & 1.116 & 0.293 \\
\rowcolor{oursbg}Ours & 3.52$\times$ & 1.57\,s & \textbf{0.052} & \textbf{0.950} & \textbf{29.66} & \textbf{0.1\%} & 86.62 & 86.84 & 74.19 & \textbf{79.03} & \textbf{76.03} & 42.85 & 57.73 & 51.25 & \textbf{69.32} & 1.159 & 0.298 \\
\midrule
\rowcolor{tierbg}\multicolumn{18}{l}{\textit{Speed-up $\approx 4.8\times$}} \\
EasyCache~\cite{zhou2025easycache} & 4.90$\times$ & 1.13\,s & 0.112 & 0.889 & 25.36 & 0.7\% & 86.41 & 86.45 & 73.18 & 77.89 & 73.62 & 42.72 & \textbf{57.82} & 51.18 & 68.66 & 1.134 & 0.295 \\
FORA~\cite{selvaraju2024fora} & 4.77$\times$ & 1.16\,s & 0.114 & 0.861 & 24.17 & 1.4\% & \textbf{87.13} & 86.58 & \textbf{74.31} & \textbf{78.78} & 71.82 & \textbf{43.22} & 57.19 & 51.22 & 68.78 & 1.135 & \textbf{0.298} \\
TaylorSeer~\cite{liu2025taylorseer} & 4.74$\times$ & 1.17\,s & 0.201 & 0.782 & 20.29 & 23.7\% & 85.46 & \textbf{86.78} & 74.15 & 77.80 & 59.11 & 43.06 & 56.39 & 50.62 & 66.67 & 1.103 & 0.295 \\
MixCache~\cite{wei2025mixcache} & 4.80$\times$ & 1.15\,s & 0.282 & 0.771 & 19.97 & 39.1\% & 84.10 & 83.47 & 71.94 & 77.32 & 60.27 & 41.59 & 51.63 & 48.97 & 64.91 & 0.926 & 0.275 \\
\rowcolor{oursbg}Ours & 4.84$\times$ & 1.14\,s & \textbf{0.094} & \textbf{0.904} & \textbf{26.48} & \textbf{0.5\%} & 87.07 & 86.48 & 73.19 & 78.33 & \textbf{75.02} & 43.11 & 57.60 & \textbf{51.34} & \textbf{69.02} & \textbf{1.146} & 0.296 \\
\bottomrule
\end{tabular}}
\end{table*}

\myparagraph{Drift correction at refresh.}
At the refresh, the full computation step yields the fresh velocity $v_s$, which differs from $v_b$ because the predicted clean image has changed.
If the velocity varied linearly between them, step $b+j$ would have used $v_b + \tfrac{j}{L}(v_s - v_b)$, so reusing $v_b$ missed the displacement:
\begin{equation}
  \delta = \dd \sum_{j=0}^{L-1} \frac{j}{L}\,(v_s - v_b) = \dd\,\frac{L-1}{2}\,(v_s - v_b)
  \label{eq:corr}
\end{equation}
over the skipped steps (\Cref{fig:correction}).
We thus add $\gamma\delta$ to the Euler update of the refresh step to correct the drift:
\begin{equation}
  x_{s+1} = x_s + \dd\, v_s + \gamma\,\delta ,
  \label{eq:update}
\end{equation}
where $\gamma \in [0, 1]$ is a damping factor that reduces the correction's noise, without an extra forward pass.
As shown in \Cref{fig:reuse}, this correction lowers the drift of velocity reuse by 21--38\% on the full model's trajectories.

\myparagraph{No correction near the end.}
However, we stop correcting in the last 10\% of steps, \ie we set $\gamma = 0$ for refreshes with $s > 0.9\,S$ (the \emph{cut}), because correcting until the last step adds fine-grained noise to some images and loses most of the correction's gain (refer to \Cref{sec:components} for more details).

%% file: sec/4_experiments.tex
\section{Experiments}
\label{sec:experiments}

\subsection{Experimental settings}
\label{sec:setup}

\myparagraph{Models and baselines.}
We evaluate \ours{} on Looped-DiT B/16~\cite{chng2026looped}, a pixel-space MMDiT~\cite{esser2024sd3} that generates $512\times512$ images, with $100$ Euler steps and classifier-free guidance~\cite{ho2022cfg} at scale $6$.
We compare against the full model and four training-free caching methods: EasyCache~\cite{zhou2025easycache}, FORA~\cite{selvaraju2024fora}, TaylorSeer~\cite{liu2025taylorseer} and MixCache~\cite{wei2025mixcache}.
All methods start from the same initial noise as the full model and are compared at two speeds, about $3.5\times$ and $4.8\times$.

\myparagraph{Benchmarks and evaluation metrics.}
We use the prompts of 9 text-to-image benchmarks: GenEval~\cite{ghosh2023geneval}, DPG-Bench~\cite{hu2024ella}, T2I-CompBench~\cite{huang2023t2icompbench}, TIIF-Bench~\cite{wei2025tiif}, SpatialGenEval~\cite{wang2026spatialgeneval}, PRISM-Bench~\cite{fang2026prism} (alignment), T2I-CoReBench~\cite{li2026corebench}, DrawBench~\cite{saharia2022imagen} and HPSv2~\cite{wu2023hpsv2}.
Main results follow each benchmark's official protocol on all of its prompts (28,260 images), with \mbox{Qwen3.5-35B-A3B}~\cite{qwen35blog} as the judge for TIIF-Bench, SpatialGenEval, PRISM-Bench and T2I-CoReBench.
For TIIF-Bench, we report its text prompts, scored by its own OCR recall (the share of quoted words recognized), separately from its other prompts.
We report each benchmark's own score (DrawBench and HPSv2 have none) and, over all images, ImageReward~\cite{xu2023imagereward} and HPSv2.1~\cite{wu2023hpsv2}.
To assess fidelity to the full model, we also report LPIPS~\cite{zhang2018lpips}, SSIM~\cite{wang2004ssim} and PSNR against its image from the same noise, and the share of images with LPIPS $>0.3$, which we count as a different picture. These metrics measure deviation, not quality.
For efficiency, we report the speed-up as the full model's latency divided by a method's.

\myparagraph{Implementation details.}
All experiments run on a single NVIDIA H200 GPU.
We set $\tau = 0.02$ and $0.03$ for about $3.5\times$ and $4.8\times$, and $\kappa = 12$, $w_{\min} = 6$, $w_{\max} = 20$, $\gamma = 0.7$. All parameters are chosen once on the 1,122 analysis images of \cref{sec:method} and kept fixed.
EasyCache~\cite{zhou2025easycache} uses its official setting ($\tau = 0.05$, 20\% warm-up) at $3.56\times$, and $\tau = 0.045$ with a 10\% warm-up at $4.90\times$.
With their default warm-up of one or three steps, FORA~\cite{selvaraju2024fora} and TaylorSeer~\cite{liu2025taylorseer} turn most images into a different picture (see the \supp), so we give both a 10-step warm-up, after which they fully compute every 5th step (about $3.5\times$) or every 9th step (about $4.8\times$), and reuse (FORA) or forecast (TaylorSeer, first order) the features in between.
For MixCache~\cite{wei2025mixcache}, which ends the warm-up of each image once its output change falls below a profiled threshold and then mixes step-, guidance- and block-level reuse, we tune the interval and threshold to each speed.
\begin{figure*}[t]
  \centering
  \includegraphics[width=\textwidth]{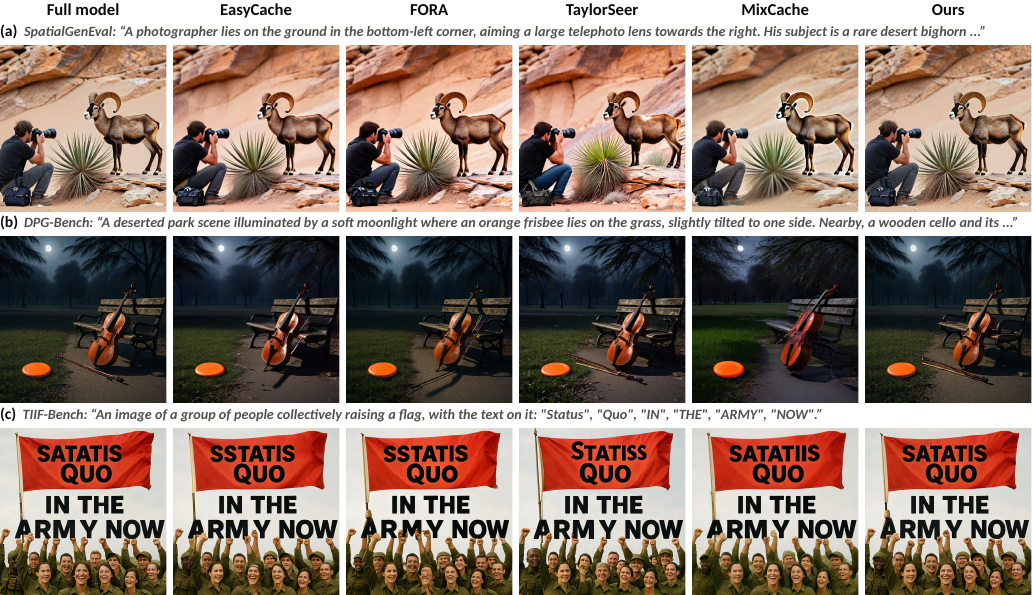}
  \caption{\textbf{Qualitative comparison at about $3.5\times$} (the runs of \Cref{tab:main}). \textbf{(a)}~All other methods blur the layered rock face, and TaylorSeer also turns the grey trousers into jeans and the black bag into a green one. \textbf{(b)}~EasyCache and MixCache take the bow off the ground, and FORA stands it upright next to the cello. \textbf{(c)}~EasyCache and FORA write ``SSTATIS'', TaylorSeer ``STATISS'' and MixCache ``SATATIIS'' where the full model writes ``SATATIS'', which ours reproduces letter for letter.}
  \label{fig:methods}
\end{figure*}

\subsection{Main results}
\label{sec:main}

\Cref{tab:main} compares the methods at about $3.5\times$ and $4.8\times$ on all nine benchmarks.
At both speeds, our \ours{} is the closest to the full model in all four fidelity measures, while running nearly as fast as the fastest method (EasyCache at $3.56\times$ and $4.90\times$, against our $3.52\times$ and $4.84\times$).
Its LPIPS is 26\% lower than that of the next best method at $3.5\times$ (FORA) and 16\% lower at $4.8\times$ (EasyCache), and it rarely turns an image into a different picture (0.1\% and 0.5\% of the images), whereas TaylorSeer and MixCache do so for 23.7\% and 39.1\% of the images at $4.8\times$.
On the benchmark scores, \ours{} keeps the highest average at both speeds (69.32 and 69.02), which retains 99.4\% and 99.0\% of the full model's average (69.71).
Specifically, the methods differ most in text rendering: our \ours{} keeps the highest OCR recall at both speeds and, at $4.8\times$, loses only 2.0 points, against 3.4 to 17.9 points for the other methods.

\myparagraph{Qualitative comparison.}
\label{sec:visual}
\Cref{fig:methods} shows the other methods blur fine textures (a), move objects (b) or misspell rendered text (c), whereas ours stays close to the full model.

\subsection{Ablation study}
\label{sec:ablation}
All ablations use 2,079 images from 1,787 prompts, drawn from every category of the nine benchmarks.

\providecommand{\cmark}{\ding{51}}
\providecommand{\xmark}{\ding{55}}
\begin{table*}[t]
\centering
\caption{\textbf{Ablation study on \ours{}}, all at about the same speed ($3.42$--$3.46\times$). The grey shaded row is the default setting. \textbf{(a)}~``LA Wm.'': loop-guided adaptive (\cmark) or a fixed 12 steps (\xmark). ``DV Ca.'': drift-corrected velocity cache (\cmark) or residual reuse (\xmark).
\textbf{(b)}~With the drift-corrected velocity cache. ``Signal'': the signal that ends the warm-up, \ie the output change (Output), the pre-loop update (Pre-loop) or the loop update (Loop). ``Fixed'': 12 steps. Random: the adaptive lengths shuffled within each benchmark. $\Delta$LPIPS: \vs a fixed warm-up of the row's cost. \textbf{(c)}~Without drift correction at refresh, with the signals of (b). Reuse: residual or velocity reuse on the skipped steps. \textbf{(d)}~The velocity reuse ($\gamma = 0.7$). ``Always'': correction at every refresh. $t \le 0.9\,S$: no correction in the last 10\% of steps.}
\label{tab:ablation}
\scriptsize
\setlength{\tabcolsep}{1.5pt}
\begin{minipage}[t]{0.25\textwidth}
\vspace{0pt}\centering
\textbf{(a) Effectiveness of each component.}\\[2pt]
\begin{tabular}{@{}cc ccc@{}}
\toprule
LA Wm. & DV Ca. & LPIPS$\downarrow$ & SSIM$\uparrow$ & PSNR$\uparrow$ \\
\midrule
\xmark & \xmark & 0.0629 & 0.9384 & 28.15 \\
\cmark & \xmark & 0.0611 & 0.9405 & 28.11 \\
\xmark & \cmark & 0.0528 & 0.9479 & 29.14 \\
\rowcolor{ablbg}\cmark & \cmark & \textbf{0.0510} & \textbf{0.9500} & \textbf{29.16} \\
\bottomrule
\end{tabular}
\end{minipage}\hfill
\begin{minipage}[t]{0.257\textwidth}
\vspace{0pt}\centering
\textbf{(b) Adaptive warm-up signal}\\[2pt]
\begin{tabular}{@{}l cccc@{}}
\toprule
Signal & LPIPS$\downarrow$ & SSIM$\uparrow$ & PSNR$\uparrow$ & $\Delta$LPIPS \\
\midrule
Fixed & 0.0528 & 0.9479 & 29.14 & -- \\
Random & 0.0527 & 0.9483 & 29.14 & $+1.3\%$ \\
Output & 0.0526 & 0.9489 & 29.08 & $-0.2\%$ \\
Pre-loop & 0.0523 & 0.9488 & 29.14 & $-0.7\%$ \\
\rowcolor{ablbg}Loop & \textbf{0.0510} & \textbf{0.9500} & \textbf{29.16} & $\mathbf{-3.1\%}$ \\
\bottomrule
\end{tabular}
\end{minipage}\hfill
\begin{minipage}[t]{0.25\textwidth}
\vspace{0pt}\centering
\textbf{(c) Caching type, no drift correction}\\[2pt]
\begin{tabular}{@{}ll ccc@{}}
\toprule
Signal & Reuse & LPIPS$\downarrow$ & SSIM$\uparrow$ & PSNR$\uparrow$ \\
\midrule
Fixed & Residual & 0.0629 & 0.9384 & 28.15 \\
Fixed & Velocity & 0.0605 & 0.9448 & \textbf{28.88} \\
Output & Residual & 0.0630 & 0.9391 & 28.04 \\
Output & Velocity & 0.0604 & 0.9455 & 28.80 \\
Loop & Residual & 0.0611 & 0.9405 & 28.11 \\
Loop & Velocity & \textbf{0.0589} & \textbf{0.9463} & 28.85 \\
\bottomrule
\end{tabular}
\end{minipage}\hfill
\begin{minipage}[t]{0.215\textwidth}
\vspace{0pt}\centering
\textbf{(d) Drift correction}\\[2pt]
\begin{tabular}{@{}l ccc@{}}
\toprule
Correction & LPIPS$\downarrow$ & SSIM$\uparrow$ & PSNR$\uparrow$ \\
\midrule
None & 0.0589 & 0.9463 & 28.85 \\
Always & 0.0576 & 0.9414 & 28.86 \\
\rowcolor{ablbg}$t \le 0.9\,S$ & \textbf{0.0510} & \textbf{0.9500} & \textbf{29.16} \\
\bottomrule
\end{tabular}
\end{minipage}
\vspace{-6pt}
\end{table*}

\myparagraph{Effectiveness of each component.}
\label{sec:components}
\Cref{tab:ablation}(a) shows that both components are effective, alone and together.
Compared with using neither, the loop-guided adaptive warm-up alone lowers LPIPS by 2.9\%, and the drift-corrected velocity cache alone by 16.1\%.
Using both lowers LPIPS by 18.9\% and raises PSNR by 1.0\,dB.
The gains add up because the two components reduce different errors: the drift-corrected cache lowers the error of every skipped step, while the warm-up moves full steps to the images that need them.

\begin{figure}[!tp]
  \centering
  \includegraphics[width=0.83\columnwidth]{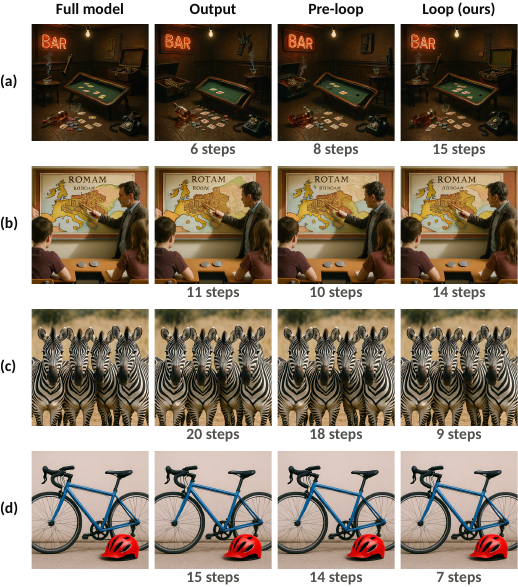}
  \caption{\textbf{Warm-up ended by each signal} (same rule and total compute; below each image: warm-up length).
  The output change and the pre-loop update end the warm-up early, and the cached steps change the image:
  \textbf{(a)}~the open trumpet case moves to the left;
  \textbf{(b)}~the map's title ``ROMAM'' becomes ``ROTAM''.
  The loop update keeps both.
  \textbf{(c, d)}~On images that need few steps, the loop update ends the warm-up after 9 and 7 steps, with the same result.}
  \label{fig:signal_examples}
\end{figure}

\myparagraph{Warm-up signal.}
\label{sec:signals}
\Cref{tab:ablation}(b) keeps the drift-corrected cache and changes only how the warm-up ends.
Shuffling the adaptive lengths within each benchmark (Random) removes the gain, so what matters is which images receive the full steps, not that the length varies.
Ending the warm-up on the output change or on the \emph{pre-loop update}, \ie the change that the pre-loop blocks make to the embedded input, stays within 1\% of the fixed warm-up in LPIPS, whereas the loop update is 3.1\% closer to the full model.
On two images that need a long warm-up and two that do not, \Cref{fig:signal_examples} confirms that the loop update is the most reliable proxy for commitment.

\myparagraph{Caching type.}
\Cref{tab:ablation}(c) removes the drift correction and compares the two caching types under each warm-up signal.
Velocity reuse outperforms residual reuse in all three measures with every signal.
With either caching type, the loop update lowers LPIPS by 2.9\% and 2.6\% relative to the fixed warm-up, whereas with residual reuse the output change does not (0.0630 \vs 0.0629).

\myparagraph{Drift correction.}
\Cref{tab:ablation}(d) adds the correction to velocity reuse.
Correcting at each refresh before the last 10\% of steps improves all three measures, while correcting all steps loses most of this gain and lowers SSIM below no correction.

\begin{table*}[t]
\centering
\scriptsize
\setlength{\tabcolsep}{3pt}
\begin{minipage}[b]{0.655\textwidth}
\caption{\textbf{Analysis of the adaptive warm-up.} \textbf{(a)}~Ours \vs Fixed (12 steps), with images grouped by $w$, the warm-up length by our rule (\cref{eq:gate}). \textbf{(b)}~Different warm-up signals with images grouped by the ``Oracle'', \ie the per-image lengths that minimize the mean LPIPS at the same total cost. ``Steps'': mean warm-up length. ``($x$\%)'': $x$\% images in each group.}
\label{tab:alloc}
\end{minipage}\hfill
\begin{minipage}[b]{0.33\textwidth}
\caption{\textbf{Threshold $\kappa$} of the adaptive warm-up (\cref{eq:gate}), at $\tau = 0.02$. Steps: mean warm-up length. Fixed: a fixed warm-up of the same cost.
Shaded: default \ours{}.
}
\label{tab:kappa}
\end{minipage}\\
\begin{minipage}[t]{0.31\textwidth}
\vspace{0pt}\centering
\textbf{(a) Grouped by our warm-up}\\[2pt]
\begin{tabular}{@{}llcccc@{}}
\toprule
$w$ & & Steps & LPIPS$\downarrow$ & SSIM$\uparrow$ & PSNR$\uparrow$ \\
\midrule
\multirow{2}{*}{\begin{tabular}{@{}l@{}}6--9\\(26\%)\end{tabular}} & Fixed & 12.0 & 0.0359 & 0.9644 & 32.36 \\
 & Ours & 8.2 & 0.0399 & 0.9604 & 31.36 \\
\midrule
\multirow{2}{*}{\begin{tabular}{@{}l@{}}10--15\\(54\%)\end{tabular}} & Fixed & 12.0 & 0.0509 & 0.9508 & 28.96 \\
 & Ours & 12.1 & 0.0508 & 0.9512 & 28.91 \\
\midrule
\multirow{2}{*}{\begin{tabular}{@{}l@{}}16--20\\(20\%)\end{tabular}} & Fixed & 12.0 & 0.0809 & 0.9173 & 25.28 \\
 & Ours & 18.2 & 0.0665 & 0.9328 & 26.88 \\
\midrule
\multirow{2}{*}{All} & Fixed & 12.0 & 0.0528 & 0.9479 & 29.14 \\
 & Ours & 12.2 & 0.0510 & 0.9500 & 29.16 \\
\bottomrule
\end{tabular}
\end{minipage}\hfill
\begin{minipage}[t]{0.33\textwidth}
\vspace{0pt}\centering
\renewcommand{\arraystretch}{0.8}%
\textbf{(b) Grouped by the oracle warm-up}\\[2pt]
\begin{tabular}{@{}llcccc@{}}
\toprule
Oracle & & Steps & LPIPS$\downarrow$ & SSIM$\uparrow$ & PSNR$\uparrow$ \\
\midrule
\multirow{4}{*}{\begin{tabular}{@{}l@{}}6--9\\(39\%)\end{tabular}} & Fixed & 12.0 & \textbf{0.0405} & \textbf{0.9587} & \textbf{31.06} \\
 & Output & 10.8 & 0.0412 & 0.9581 & 30.70 \\
 & Pre-loop & 11.1 & 0.0406 & 0.9586 & 30.86 \\
 & Loop & 10.5 & 0.0414 & 0.9579 & 30.70 \\
\specialrule{\lightrulewidth}{0.5pt}{1pt}
\multirow{4}{*}{\begin{tabular}{@{}l@{}}10--15\\(34\%)\end{tabular}} & Fixed & 12.0 & \textbf{0.0494} & \textbf{0.9504} & \textbf{28.71} \\
 & Output & 13.0 & 0.0512 & 0.9494 & 28.47 \\
 & Pre-loop & 12.7 & 0.0503 & 0.9500 & 28.56 \\
 & Loop & 12.6 & 0.0497 & \textbf{0.9504} & 28.53 \\
\specialrule{\lightrulewidth}{0.5pt}{1pt}
\multirow{4}{*}{\begin{tabular}{@{}l@{}}16--20\\(27\%)\end{tabular}} & Fixed & 12.0 & 0.0753 & 0.9287 & 26.87 \\
 & Output & 13.5 & 0.0710 & 0.9348 & 27.49 \\
 & Pre-loop & 13.2 & 0.0721 & 0.9329 & 27.34 \\
 & Loop & 14.2 & \textbf{0.0666} & \textbf{0.9382} & \textbf{27.70} \\
\bottomrule
\end{tabular}
\end{minipage}\hfill
\begin{minipage}[t]{0.33\textwidth}
\vspace{0pt}\centering
\renewcommand{\arraystretch}{0.8}%
\textbf{\vphantom{(c)}}\\[-3.5pt]%
\begin{tabular}{@{}llll ccc@{}}
\toprule
$\kappa$ & Steps & Speed & & LPIPS$\downarrow$ & SSIM$\uparrow$ & PSNR$\uparrow$ \\
\midrule
\multirow{2}{*}{6} & \multirow{2}{*}{18.4} & \multirow{2}{*}{2.97$\times$} & Fixed & 0.0439 & 0.9575 & 30.68 \\
 & & & Ours & 0.0432 & 0.9582 & 30.72 \\
\specialrule{\lightrulewidth}{0.5pt}{1pt}
\multirow{2}{*}{8} & \multirow{2}{*}{16.1} & \multirow{2}{*}{3.14$\times$} & Fixed & 0.0468 & 0.9547 & 30.17 \\
 & & & Ours & 0.0452 & 0.9561 & 30.21 \\
\specialrule{\lightrulewidth}{0.5pt}{1pt}
\multirow{2}{*}{10} & \multirow{2}{*}{14.0} & \multirow{2}{*}{3.31$\times$} & Fixed & 0.0497 & 0.9516 & 29.66 \\
 & & & Ours & 0.0477 & 0.9536 & 29.70 \\
\specialrule{\lightrulewidth}{0.5pt}{1pt}
\multirow{2}{*}{12} & \multirow{2}{*}{12.2} & \multirow{2}{*}{3.45$\times$} & Fixed & 0.0528 & 0.9479 & 29.14 \\
 & & & \cellcolor{ablbg}Ours & \cellcolor{ablbg}0.0510 & \cellcolor{ablbg}0.9500 & \multicolumn{1}{>{\columncolor{ablbg}[\tabcolsep][0pt]}c@{}}{29.16} \\
\specialrule{\lightrulewidth}{0.5pt}{1pt}
\multirow{2}{*}{15} & \multirow{2}{*}{10.3} & \multirow{2}{*}{3.59$\times$} & Fixed & 0.0568 & 0.9440 & 28.60 \\
 & & & Ours & 0.0548 & 0.9461 & 28.65 \\
\specialrule{\lightrulewidth}{0.5pt}{1pt}
\multirow{2}{*}{20} & \multirow{2}{*}{8.4} & \multirow{2}{*}{3.71$\times$} & Fixed & 0.0622 & 0.9378 & 27.95 \\
 & & & Ours & 0.0598 & 0.9406 & 28.02 \\
\bottomrule
\end{tabular}
\end{minipage}
\vspace{-6pt}
\end{table*}

\myparagraph{Where the warm-up steps go?}
\label{sec:warmup}
\Cref{tab:alloc} shows where the gain of the adaptive warm-up comes from.
In \Cref{tab:alloc}(a), images are grouped by the warm-up our rule gives them and compared with a fixed 12-step warm-up on the same images.
The rule shortens the warm-up to about 8 steps for a quarter of the images, which lose a little but remain the closest to the full model, and extends it to about 18 steps for a fifth of them, which come 18\% closer to the full model with 1.6\,dB higher PSNR.
The remaining half keeps about 12 steps and barely changes.
In \Cref{tab:alloc}(b), images are grouped by the warm-up an oracle would give them at the same total cost.
The loop update gives the images that need 16--20 steps the most full steps, about 14 instead of 12, so that they come 11.5\% closer to the full model, against 5.7\% and 4.2\% with the output change and the pre-loop update.

\myparagraph{Threshold $\kappa$.}
\label{sec:threshold}
\Cref{tab:kappa} varies $\kappa$ from 6 to 20 at $\tau = 0.02$: a larger $\kappa$ ends the warm-up earlier and raises the speed from $3.0\times$ to $3.7\times$.
At every $\kappa$, the adaptive warm-up is closer to the full model in LPIPS than a fixed one of the same cost.

%% file: sec/5_conclusion.tex
\section{Conclusion}
\label{sec:conclusion}

We presented \ours{}, a training-free caching method that lets the loop of a looped DiT decide when caching starts.
On Looped-DiT, the loop update is a better signal of when an image commits than the output change.
Our loop-guided adaptive warm-up therefore ends once this update settles, shifting full steps from images that commit early to those that commit late.
Our drift-corrected velocity cache then reuses the velocity instead of the residual on skipped steps and adds back the displacement they missed at each refresh, at no extra cost.
At about $3.5\times$ and $4.8\times$ speed-ups, \ours{} is the closest of the compared methods to the full model in every fidelity measure, with the highest average benchmark score among them.
Extending the loop signal to other looped models and samplers, and finding a comparable one in non-looped DiTs, are promising directions.

%% file: sec/6_llm_statement.tex
\section*{LLM Usage Statement}
We used Claude Opus 5.5 to write most of the code, run experiments, plot figures, search related work and polish the text.
The authors designed the method and the experiments, checked all code, results and citations, and take full responsibility for the paper.

%% file: sec/X_suppl.tex
\clearpage
\maketitlesupplementary
\appendix
\setcounter{table}{0}\renewcommand{\thetable}{S\arabic{table}}
\setcounter{figure}{0}\renewcommand{\thefigure}{S\arabic{figure}}
\renewcommand{\thealgorithm}{S\arabic{algorithm}}

This supplement provides implementation and evaluation details (\Cref{sec:supp_impl}), further analysis of the loop-guided adaptive warm-up (\Cref{sec:supp_warmup}), the choice of the hyperparameters (\Cref{sec:supp_hyper}), and further visual comparisons (\Cref{sec:supp_results}).

\section{Implementation and evaluation details}
\label{sec:supp_impl}

\subsection{Data}
\label{sec:supp_data}
We split the prompts of each benchmark into two halves.
The analyses of \Cref{sec:method} (\Cref{fig:need}(b), \Cref{fig:signal,fig:reuse}) and the choice of every parameter of our method use a subset of 1,122 images from one half.
The ablations of \Cref{sec:ablation} use a subset of the other half, 2,079 images of 1,787 prompts.
The main results use all prompts of every benchmark (28,260 images per method; \Cref{tab:supp_bench}).

\subsection{Algorithm of \ours{}}
\label{sec:supp_alg}
\Cref{alg:sampler} lists \ours{} as changes to EasyCache.

\subsection{Compared methods}
\label{sec:supp_baselines}

\myparagraph{EasyCache.}
We apply EasyCache~\cite{zhou2025easycache} to Looped-DiT in velocity space, with its refresh rule (\cref{eq:easy}) and residual reuse (\cref{eq:residual}).
\Cref{tab:main} runs it in its official setting ($\tau = 0.05$, a warm-up of 20\% of the steps) at about $3.5\times$, and with $\tau = 0.045$ and a 10\% warm-up at about $4.8\times$.

\input{sec/alg_sampler}

\myparagraph{FORA and TaylorSeer.}
The blocks of Looped-DiT add their attention and MLP outputs to the residual stream without timestep gating, so we cache, for every block application, its output minus its input, per guidance branch.
FORA~\cite{selvaraju2024fora} reuses these offsets from the last full step, and TaylorSeer~\cite{liu2025taylorseer} extrapolates them with a Taylor expansion in the step index from finite differences of past full steps; our TaylorSeer follows its official code.
In their default settings, FORA computes every 4th step in full (counted from the last step, as in its official code), and TaylorSeer the first 3 steps and then every 4th step, with a second-order expansion.
On the full benchmarks, these settings turn 80\% (FORA) and 96\% (TaylorSeer) of the images into a different picture (LPIPS $>0.3$).
The images stay coherent, but both methods change the composition, and TaylorSeer also oversaturates colors.
The benchmark scores drop accordingly: FORA loses 1.7--2.4 points on four of the seven benchmarks with a score, 5.3 points on PRISM-Bench and 18.1 points on TIIF$_\text{text}$, and TaylorSeer about 20 points on GenEval.
With a 10-step warm-up and then every 5th step in full (28 full steps; the defaults: 26 and 28), the LPIPS of FORA on the 2,079 ablation images falls from 0.420 to 0.070, and that of TaylorSeer from 0.561 to 0.166 (second order) or 0.088 (first order).
\Cref{tab:main} therefore runs both with the 10-step warm-up, then every 5th step (about $3.5\times$) or every 9th step (about $4.8\times$), and TaylorSeer with the first-order expansion.

\myparagraph{MixCache.}
We implement MixCache~\cite{wei2025mixcache} from its paper.
Its warm-up ends once the output change between consecutive steps falls below a threshold $\theta$.
Afterwards, the change measured at each full step sets the number of steps until the next one (at most $n$), and each step in between reuses the whole step, the unconditional branch, or the output of block application 8, 16 or 24 of 32 (as blocks 10, 20 and 30 of 40 in Wan2.1), whichever has the lowest error estimate.
The thresholds and error estimates are profiled offline on Looped-DiT, as in the paper.
We tune its two speed controls, $n$ and $\theta$, for each speed: $n = 25$ and $\theta = 0.037$ at about $3.5\times$, and $n = 40$ and $\theta = 0.082$ at about $4.8\times$.

\subsection{Evaluation}
\label{sec:supp_eval}

\myparagraph{Benchmarks.}
\Cref{tab:supp_bench} lists the prompts and images of each benchmark.
We follow each benchmark's official protocol, number of images per prompt and scorer, except that Qwen3.5-35B-A3B replaces the judge models of TIIF-Bench, SpatialGenEval, PRISM-Bench (alignment) and T2I-CoReBench.
T2I-CompBench uses its attribute-binding prompts (color, shape and texture), scored with BLIP-VQA.
As in \Cref{tab:main}, TIIF-Bench is split in two: TIIF$_\text{inst}$ is the judge's score on its 38 non-text categories, and TIIF$_\text{text}$ is the share of the quoted words of its 300 text prompts that PaddleOCR reads back, TIIF-Bench's text-rendering metric.
DrawBench and HPSv2 enter only the fidelity and preference metrics.
LPIPS (AlexNet), SSIM and PSNR compare each image with the full model's image from the same prompt and noise.
Speed-up is the latency of the full model divided by that of the method, at batch size 1 on one H200, for 100 steps with guidance, without the text encoder.

\begin{table}[t]
\centering
\caption{\textbf{Benchmarks.} Prompts and images per method in the main results (Images), and images in the analyses of \Cref{sec:method} and in the ablations.}
\label{tab:supp_bench}
\scriptsize
\setlength{\tabcolsep}{3.5pt}
\renewcommand{\arraystretch}{0.9}
\begin{tabular}{lrrrrr}
\toprule
Benchmark & Prompts & Per prompt & Images & Analyses & Ablations \\
\midrule
GenEval & 553 & 4 & 2,212 & 102 & 204 \\
DPG-Bench & 1,065 & 4 & 4,260 & 128 & 256 \\
T2I-CompBench & 900 & 10 & 9,000 & 150 & 300 \\
TIIF-Bench & 2,538 & 1 & 2,538 & 188 & 226 \\
SpatialGenEval & 1,230 & 1 & 1,230 & 75 & 150 \\
PRISM-Bench & 700 & 1 & 700 & 80 & 160 \\
T2I-CoReBench & 1,080 & 4 & 4,320 & 99 & 183 \\
DrawBench & 200 & 4 & 800 & 100 & 200 \\
HPSv2 & 3,200 & 1 & 3,200 & 200 & 400 \\
\midrule
All & 11,466 & & 28,260 & 1,122 & 2,079 \\
\bottomrule
\end{tabular}
\end{table}

\section{Loop-guided adaptive warm-up}
\label{sec:supp_warmup}

\subsection{The commitment step}
\label{sec:supp_need}
The commitment step (\Cref{fig:need}) is the warm-up length after which a longer warm-up barely improves an image.
For each of the 1,122 images of \Cref{sec:method}, we run the cache after a fixed warm-up of $w$ full steps, for every $w$ from 6 to 20, measure the LPIPS of each result to the full model's image, and smooth these values over $w$; here the cache uses EasyCache's refresh rule and residual reuse at $\tau = 0.02$.
The commitment step is the shortest $w$ whose LPIPS is within a small tolerance of its value at $w = 20$ (the tolerance is a quarter of the difference between its values at $w = 6$ and $w = 20$, and at least 0.01).
The median commitment step is 11, and half of the images commit between steps 7 and 15; with our cached phase in place of residual reuse, these numbers are the same.

\subsection{Output change and loop update around the commitment step}
\label{sec:supp_output}
\begin{figure*}[t]
  \centering
  \includegraphics[width=\textwidth]{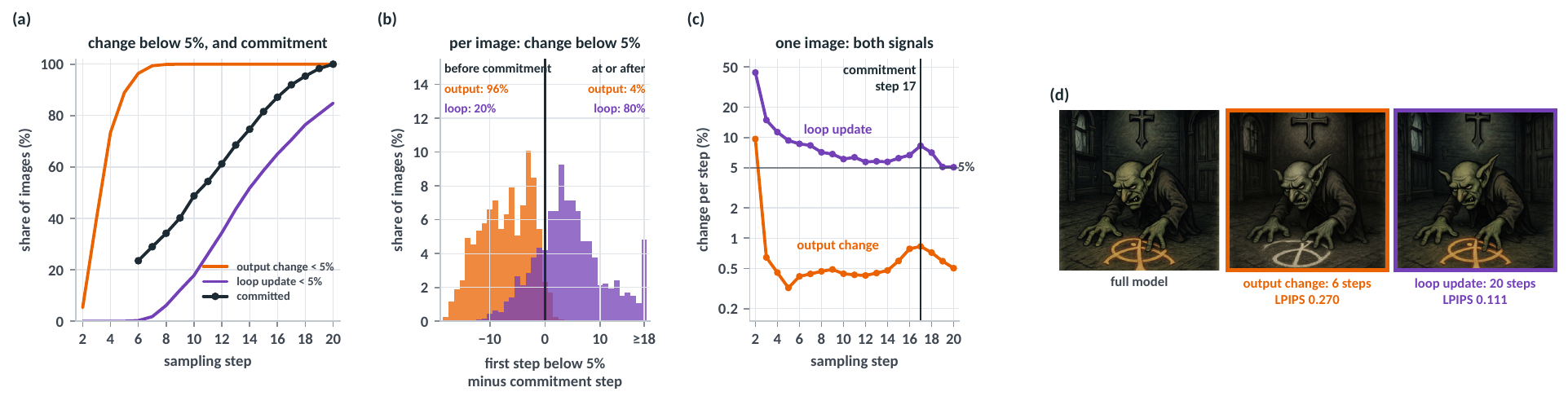}
  \caption{\textbf{Output change and loop update around the commitment step} (1,122 images of \Cref{sec:method}; orange: output change, violet: loop update).
  \textbf{(a)}~Share of images whose change has dropped below 5\%, and that have committed (black).
  \textbf{(b)}~Per image: first step with a change below 5\% minus the commitment step.
  \textbf{(c, d)}~One image: both changes per step, its commitment step (black), and its results when each signal ends the warm-up (\cref{eq:gate}, same mean warm-up).}
  \label{fig:supp_output}
\end{figure*}

\Cref{fig:supp_output} compares two signals that could tell when the warm-up may end: the output change (orange) and the change of the loop update (violet) between consecutive steps.
In (a), the orange curve rises long before the black one: the output change is below 5\% by step 4 for half of the images, but half of the images commit only by step 11.
The violet curve rises after the black one (below 5\% by step 14 for half of the images).
(b) shows, per image, how many steps before (negative) or after (positive) its commitment step the change drops below 5\%: before it for 96\% of the images with the output change, and for only 20\% with the loop update.
A small output change thus does not mean that the image has committed, whereas the loop update keeps changing while it forms.
The image in (c, d) commits at step 17, yet its output change is flat from step 3.
Ending its warm-up by the output change (step 6) changes the symbol on the floor; ending it by the loop update (step 20) keeps it.

\subsection{Fixed \vs adaptive warm-up}
\label{sec:supp_alloc}
\begin{figure}[t]
  \centering
  \includegraphics[width=0.8\columnwidth]{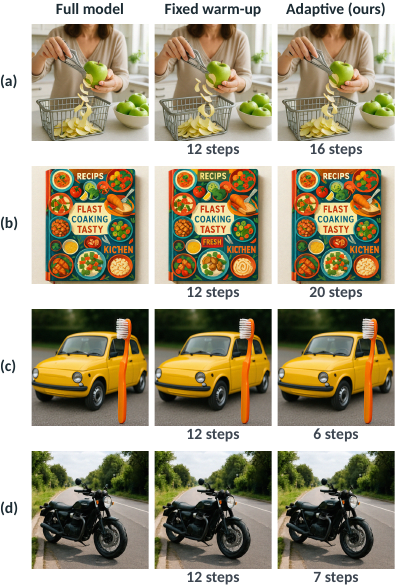}
  \caption{\textbf{Fixed \vs adaptive warm-up.}
  Each row shows the full model's image, the result with a fixed 12-step warm-up, and ours; both use the same cached phase and $\tau = 0.02$, and the warm-up length is given below each image.
  \textbf{(a, b)}~Our rule gives these images a longer warm-up (16 and 20 steps). With only 12 steps, caching changes the image (a: the peel becomes one long spiral; b: a red label appears and the dishes change); with ours, it stays as in the full model.
  \textbf{(c, d)}~Our rule gives these images a shorter warm-up (6 and 7 steps), and the result is the same as with 12 steps.}
  \label{fig:supp_warmup_examples}
\end{figure}

On all 28,260 images of the main results, the adaptive warm-up is 4.0\% [$-4.5$, $-3.5$] closer to the full model in LPIPS than a fixed 12-step warm-up with the same cached phase and cost, with SSIM 0.0021 higher and PSNR unchanged.
\Cref{fig:supp_warmup_examples} shows examples.

\section{Hyperparameters}
\label{sec:supp_hyper}
We chose every hyperparameter on the 1,122 images of \Cref{sec:method} and kept it for all speeds.

\myparagraph{Normalization.}
\Cref{eq:ratio} divides the change $d_t$ by its mean over steps 2--5.
\Cref{tab:supp_hyper}(a) compares this with dividing by one of these steps or not dividing at all: at $\tau = 0.02$, all of them perform about the same.
Dividing by a single step is less reliable, however: the best step changes with $\tau$ (step 3 at $\tau = 0.02$, step 2 at $\tau = 0.03$), and at $\tau = 0.03$ dividing by step 4 or 5 raises LPIPS by about 2\% over ours.
The mean over steps 2--5 avoids this choice.

\begin{table}[t]
\centering
\caption{\textbf{Hyperparameters} on the 1,122 images of \Cref{sec:method}, all at the same speed.
\textbf{(a)}~$d_t$ of \cref{eq:ratio} divided by its mean over steps 2--5 (ours), by one of these steps, or not at all.
\textbf{(b)}~Damping factor $\gamma$ of the drift correction; 0: no correction.
\textbf{(c)}~Step after which the drift correction stops, as a fraction of the $S$ steps; None: corrected until the last step.}
\label{tab:supp_hyper}
\scriptsize
\textbf{(a)} Normalization\\[2pt]
\setlength{\tabcolsep}{2.4pt}
\begin{tabular}{lcccccc}
\toprule
 & \multicolumn{3}{c}{$\tau = 0.02$} & \multicolumn{3}{c}{$\tau = 0.03$} \\
\cmidrule(lr){2-4} \cmidrule(l){5-7}
Divided by & LPIPS$\downarrow$ & SSIM$\uparrow$ & PSNR$\uparrow$ & LPIPS$\downarrow$ & SSIM$\uparrow$ & PSNR$\uparrow$ \\
\midrule
Mean 2--5 (ours) & 0.0512 & 0.9497 & 29.03 & 0.0885 & 0.9060 & 25.99 \\
None ($d_t$ itself) & 0.0514 & 0.9494 & 29.02 & 0.0884 & 0.9061 & 25.97 \\
Step 2 & 0.0519 & 0.9487 & 28.96 & 0.0877 & 0.9068 & 26.01 \\
Step 3 & 0.0512 & 0.9495 & 28.96 & 0.0890 & 0.9055 & 25.92 \\
Step 4 & 0.0515 & 0.9491 & 29.02 & 0.0903 & 0.9037 & 25.87 \\
Step 5 & 0.0519 & 0.9486 & 29.01 & 0.0906 & 0.9028 & 25.85 \\
\bottomrule
\end{tabular}
\\[3pt]
\setlength{\tabcolsep}{2.2pt}
\begin{tabular}[t]{lccc}
\multicolumn{4}{c}{\textbf{(b)} Damping factor $\gamma$}\\[2pt]
\toprule
$\gamma$ & LPIPS$\downarrow$ & SSIM$\uparrow$ & PSNR$\uparrow$ \\
\midrule
0 (none) & 0.0579 & 0.9466 & 28.73 \\
0.2 & 0.0555 & 0.9479 & 28.86 \\
0.5 & 0.0517 & 0.9500 & 29.07 \\
0.7 (ours) & 0.0511 & 0.9496 & 29.01 \\
1.0 & 0.0515 & 0.9482 & 28.82 \\
\bottomrule
\end{tabular}
\hfill
\begin{tabular}[t]{lccc}
\multicolumn{4}{c}{\textbf{(c)} Cut}\\[2pt]
\toprule
Cut & LPIPS$\downarrow$ & SSIM$\uparrow$ & PSNR$\uparrow$ \\
\midrule
$0.5\,S$ & 0.0546 & 0.9492 & 29.09 \\
$0.7\,S$ & 0.0524 & 0.9506 & 29.15 \\
$0.9\,S$ (ours) & 0.0511 & 0.9496 & 29.01 \\
None & 0.0580 & 0.9404 & 28.73 \\
\bottomrule
\end{tabular}
\end{table}

\myparagraph{Warm-up bounds.}
The warm-up may end at any step from $w_{\min} = 6$ to $w_{\max} = 20$; the lower bound is the first step after steps 2--5, over which \cref{eq:ratio} takes the mean.
An earlier start does not help: with the mean taken over steps 2--4 or 2--3 instead, so that the warm-up can end from step 5 or 4, the results stay the same as ours at both speeds (LPIPS within 1.1\%, no significant difference).
Raising the lower bound reduces the benefit at $\tau = 0.03$, where 14\% of the images could already end their warm-up at step 6: with $w_{\min} = 8$ they must run two more full steps, and to keep the same speed the other images get shorter warm-ups.
The adaptive warm-up is then only 0.4\% better in LPIPS than a fixed warm-up of the same cost, instead of 1.9\%.
For the upper bound, $w_{\max} = 12$ gives no gain over a fixed warm-up of the same cost at $\tau = 0.02$, and 16 to 20 perform alike.

\myparagraph{Damping factor $\gamma$.}
\label{sec:supp_gamma}
At the same cost (\Cref{tab:supp_hyper}(b)), damping factors from 0.5 to 1.0 give similar results, whereas a weaker correction is clearly worse: $\gamma = 0.2$ and no correction ($\gamma = 0$) move the result 8.6\% and 13.2\% further from the full model in LPIPS.
We use $\gamma = 0.7$, within this range.

\myparagraph{Cut.}
Correcting until the last step moves the result 13.5\% further from the full model in LPIPS, and stopping at $0.5\,S$ or $0.7\,S$ moves it 6.9\% or 2.5\% further (\Cref{tab:supp_hyper}(c)); we stop correcting after $0.9\,S$.

\section{Further visual comparisons}
\label{sec:supp_results}
\Cref{fig:supp_tiers} compares the methods at both speeds on fifteen more images from eight benchmarks.

\begin{figure*}[p]
  \centering
  \begin{subfigure}{\textwidth}
    \includegraphics[width=\textwidth]{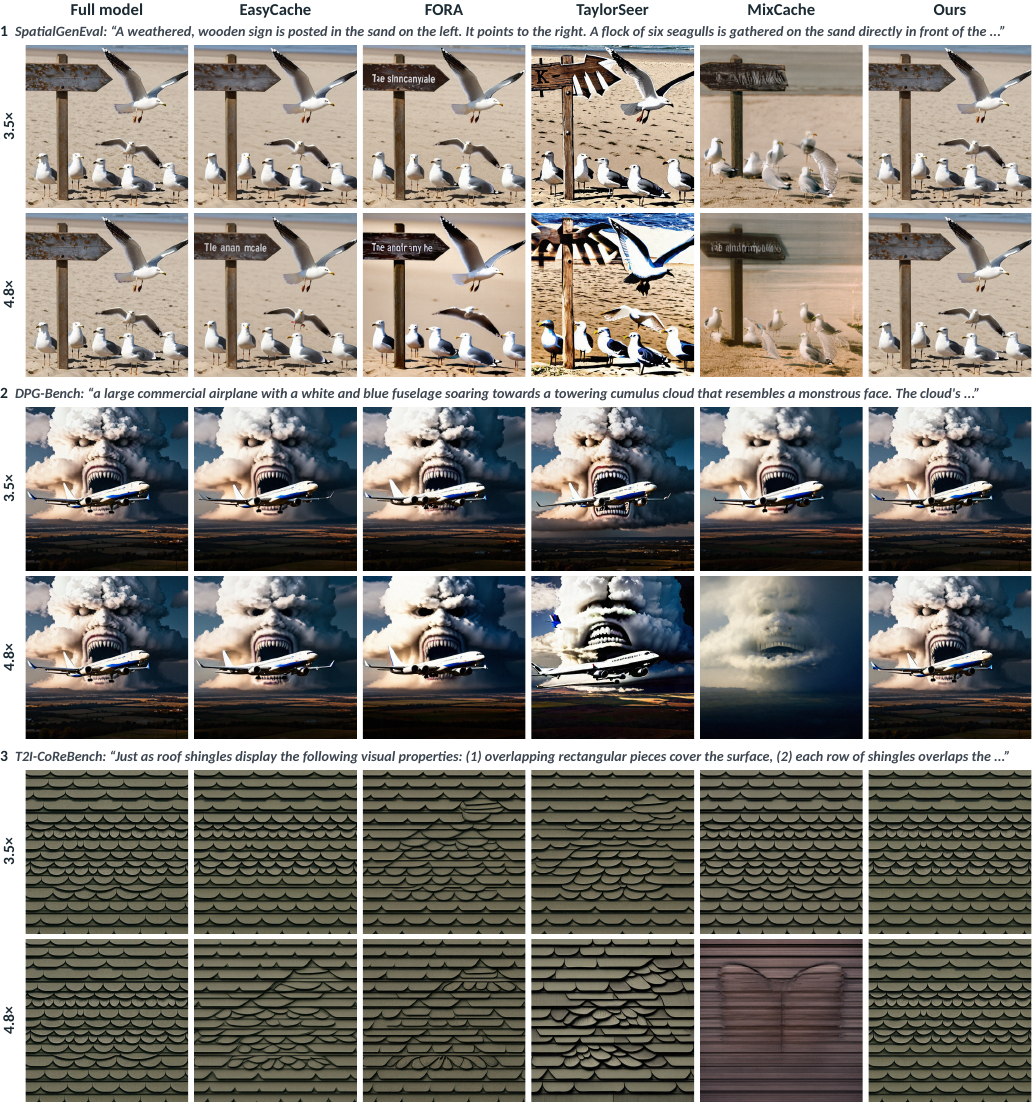}
    \caption{1: FORA writes on the sign at both speeds and EasyCache at $4.8\times$; TaylorSeer replaces the sign, and MixCache blurs the gulls.
    2: At $4.8\times$, TaylorSeer redraws the cloud, and MixCache washes out the face and drops the airplane.
    3: FORA and TaylorSeer break the rows of shingles at both speeds and EasyCache at $4.8\times$, where MixCache blurs the roof.}
    \label{fig:supp_tiers_a}
  \end{subfigure}
\end{figure*}

\begin{figure*}[p]
  \ContinuedFloat
  \centering
  \begin{subfigure}{\textwidth}
    \includegraphics[width=\textwidth]{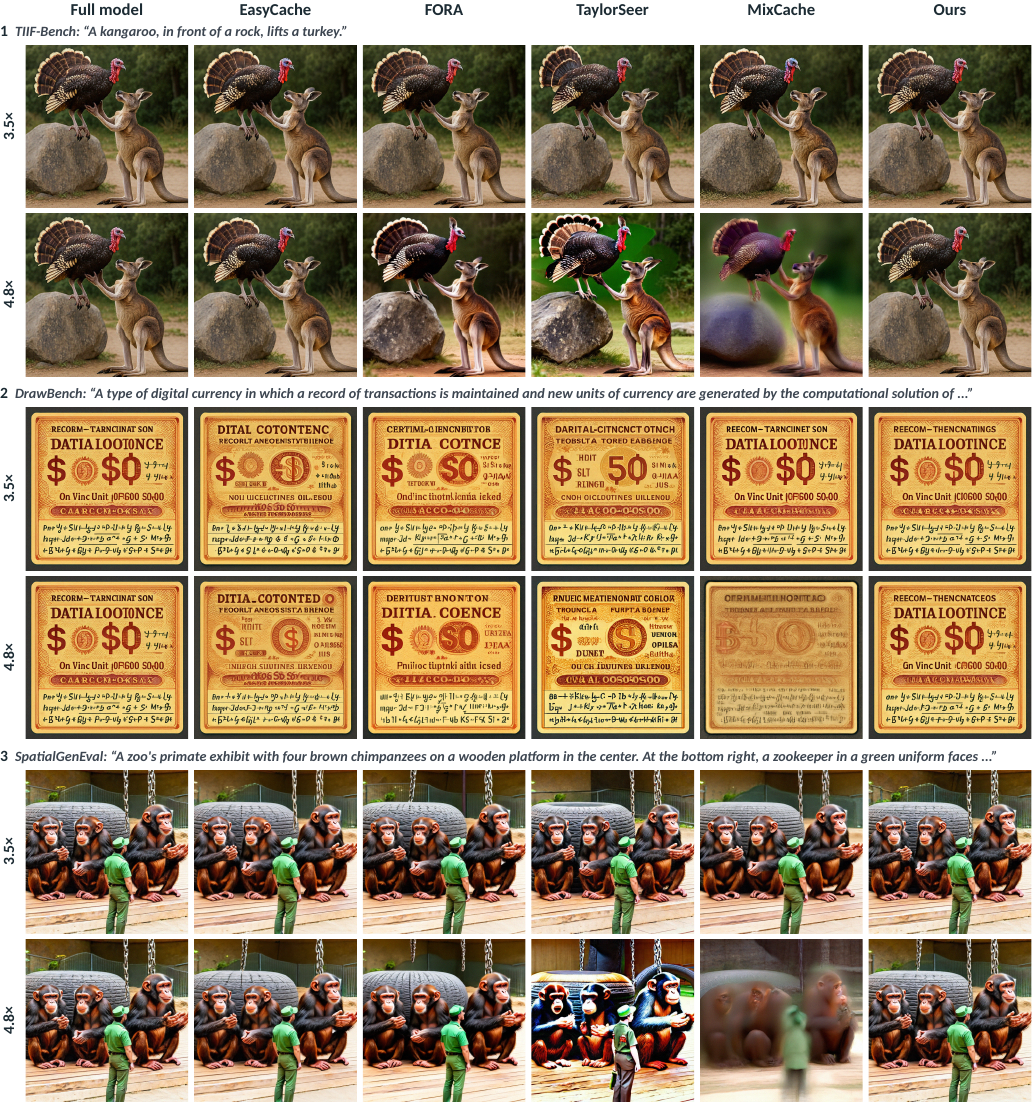}
    \caption{1: At $4.8\times$, FORA recolors the kangaroo, TaylorSeer adds a green patch, and MixCache blurs the rock.
    2: EasyCache, FORA and TaylorSeer rewrite the title at both speeds, and MixCache fades the bill at $4.8\times$.
    3: At $4.8\times$, TaylorSeer recolors the chimpanzees, and MixCache blurs the scene.}
    \label{fig:supp_tiers_b}
  \end{subfigure}
\end{figure*}

\begin{figure*}[p]
  \ContinuedFloat
  \centering
  \begin{subfigure}{\textwidth}
    \includegraphics[width=\textwidth]{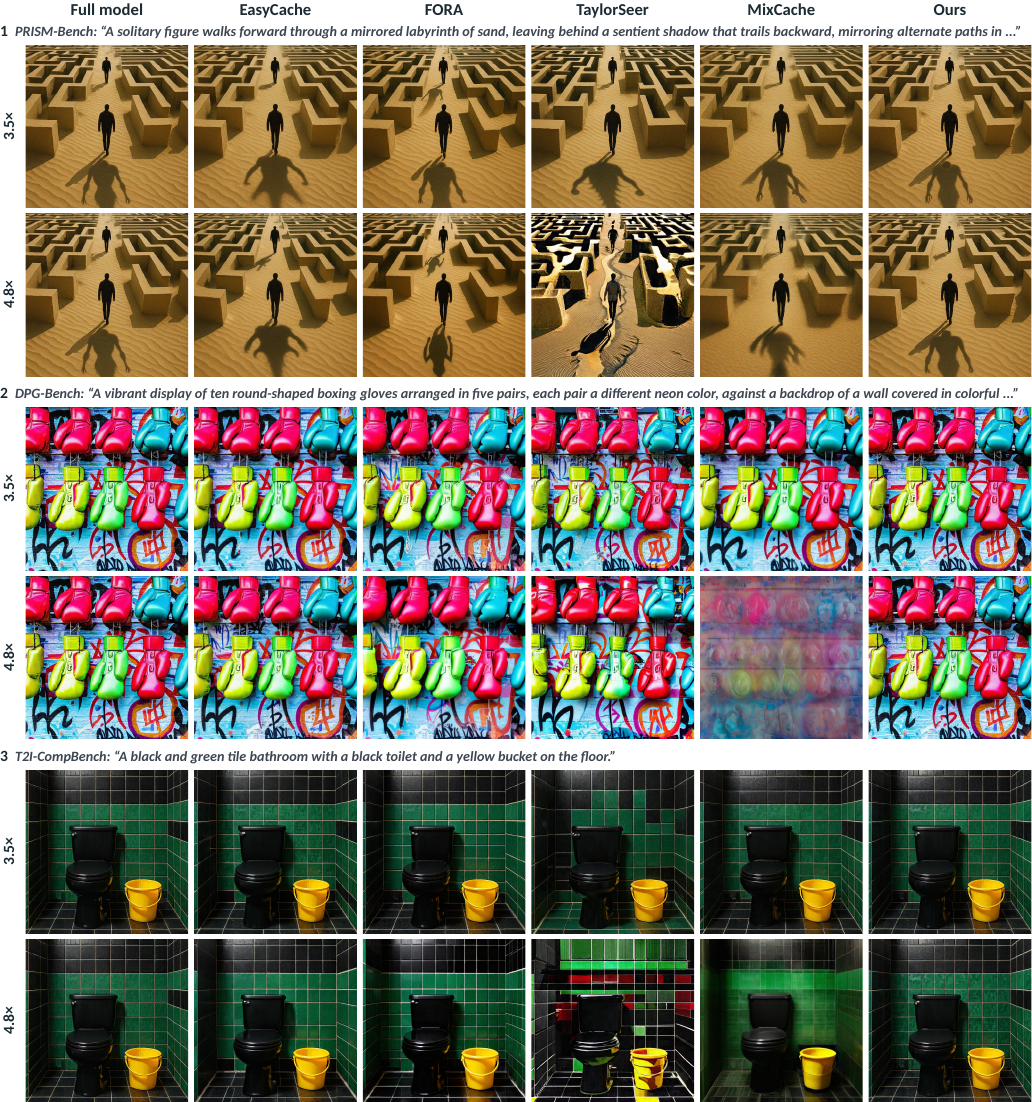}
    \caption{1: At $4.8\times$, EasyCache changes the shadow, and TaylorSeer redraws the labyrinth and the shadow.
    2: At $4.8\times$, MixCache blurs the gloves, and FORA and TaylorSeer redraw the lower ones.
    3: At $4.8\times$, TaylorSeer adds red tiles, and MixCache washes out the walls.}
    \label{fig:supp_tiers_c}
  \end{subfigure}
\end{figure*}

\begin{figure*}[p]
  \ContinuedFloat
  \centering
  \begin{subfigure}{\textwidth}
    \includegraphics[width=\textwidth]{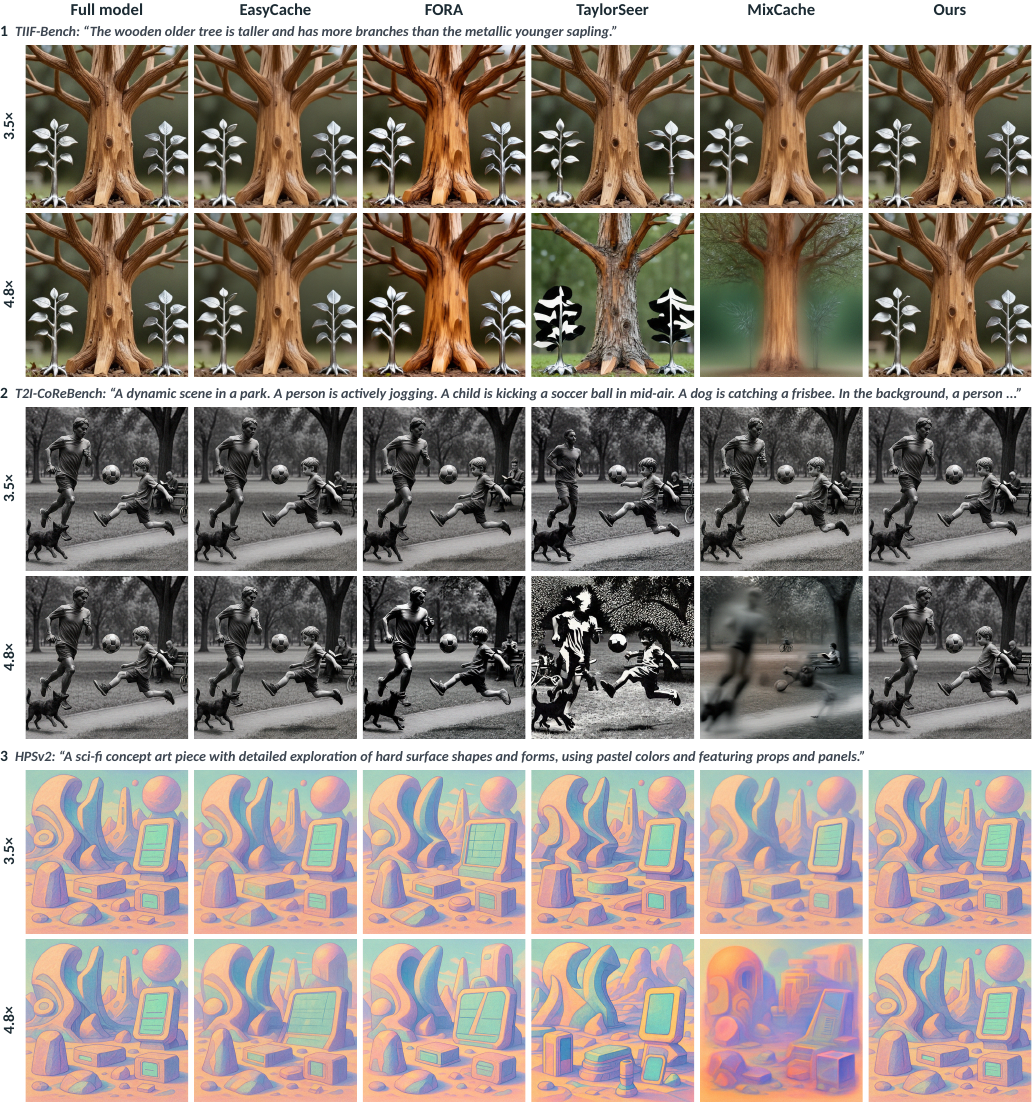}
    \caption{1: At $4.8\times$, TaylorSeer turns the saplings into black-and-white shapes, and MixCache drops them.
    2: At $4.8\times$, TaylorSeer turns the photo into a noisy drawing, and MixCache blurs the jogger.
    3: FORA changes the panel at both speeds and EasyCache at $4.8\times$, where TaylorSeer rearranges the props and MixCache washes out the scene.}
    \label{fig:supp_tiers_d}
  \end{subfigure}
\end{figure*}

\begin{figure*}[p]
  \ContinuedFloat
  \centering
  \begin{subfigure}{\textwidth}
    \includegraphics[width=\textwidth]{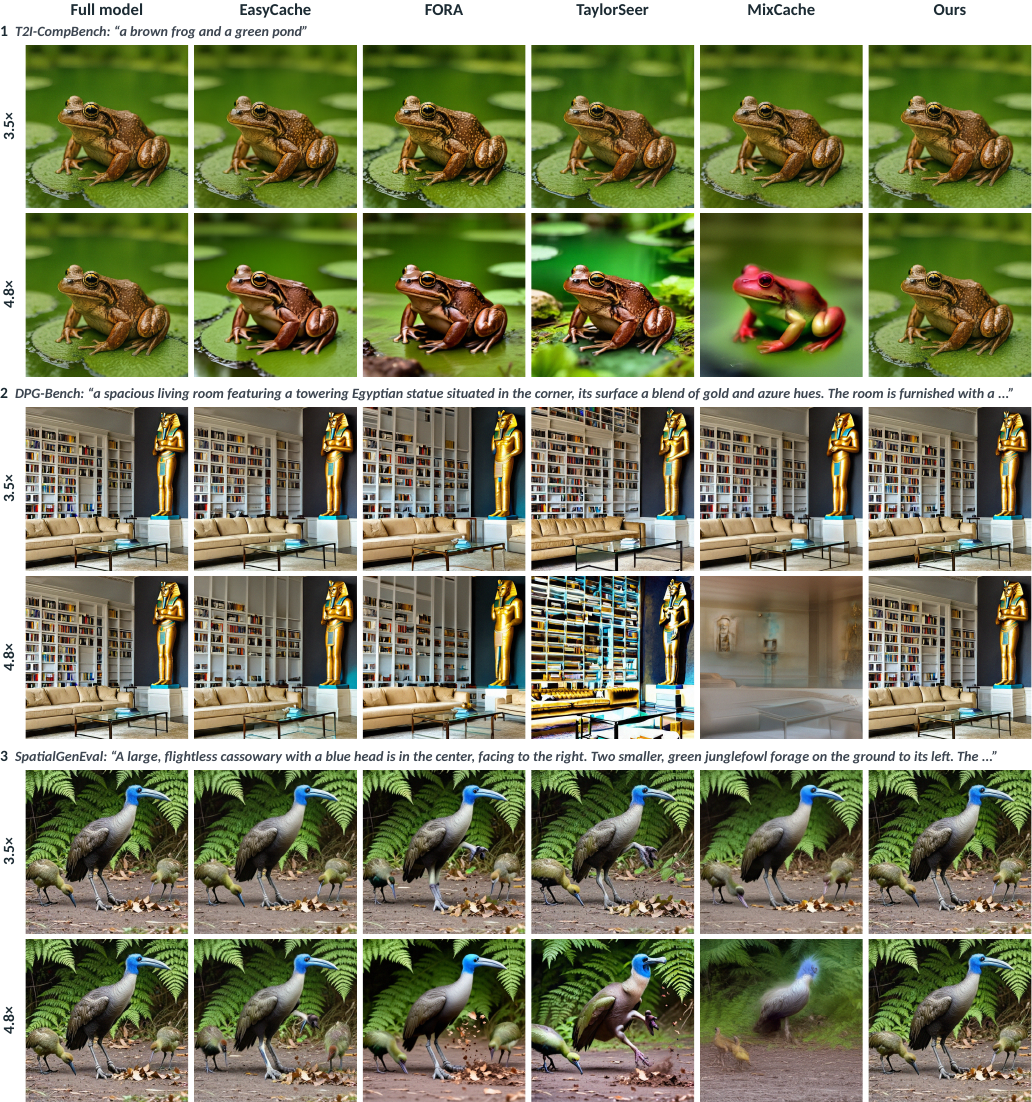}
    \caption{1: At $4.8\times$, EasyCache recolors the frog, MixCache turns it red, and TaylorSeer replaces the pond with moss.
    2: At $4.8\times$, EasyCache empties the bookshelves, TaylorSeer redraws them and the sofa, and MixCache blurs the room.
    3: At $4.8\times$, EasyCache changes the small birds, TaylorSeer changes the pose of the cassowary, and MixCache blurs the birds.}
    \label{fig:supp_tiers_e}
  \end{subfigure}
  \caption{\textbf{Visual comparison at two speeds}, in five subfigures (a)--(e) on this and the previous four pages. Each example shows every method at about $3.5\times$ (top row: EasyCache $3.56\times$, FORA and MixCache $3.47\times$, TaylorSeer $3.46\times$, ours $3.52\times$) and at about $4.8\times$ (bottom row: EasyCache $4.90\times$, FORA $4.77\times$, TaylorSeer $4.74\times$, MixCache $4.80\times$, ours $4.84\times$), from the runs of \Cref{tab:main}; the full model's image is repeated in both rows. Ours stays close to the full model at both speeds in every example.}
  \label{fig:supp_tiers}
\end{figure*}

%% file: sec/alg_sampler.tex
\makeatletter
\providecommand{\AlgAddIndent}[2]{%
  \hspace*{-#1}\hspace*{-2pt}%
  {\setlength{\fboxsep}{0pt}\colorbox{oursbg}{\makebox[\dimexpr\linewidth+2pt][l]{\hspace*{2pt}\hspace*{#1}\strut#2}}}}
\providecommand{\AlgAdd}[1]{\AlgAddIndent{\ALG@thistlm}{#1}}
\providecommand{\AlgAddTop}[1]{\AlgAddIndent{0pt}{#1}}
\providecommand{\AlgDel}[1]{{\color{gray}\sbox\z@{#1}\rlap{\rule[0.6ex]{\wd\z@}{0.4pt}}\usebox\z@}}
\makeatother

\begin{algorithm}[t]
  \small
  \caption{\ours{} as changes to EasyCache~\cite{zhou2025easycache}. Shaded lines are ours, and struck-out lines are the EasyCache lines they replace. All other lines, including the refresh rule, are EasyCache's.}
  \label{alg:sampler}
  \algrenewcommand\algorithmicrequire{\textbf{Input:}}
  \begin{algorithmic}[1]
    \Require noise $x_1$, tolerance threshold $\tau$, $S$ steps of size $\dd = 1/S$
    \Statex \AlgAddTop{$\kappa = 12$, $w_{\min} = 6$, $w_{\max} = 20$, $\gamma = 0.7$ \Comment{fixed for all speeds}}
    \State $\mathit{warm} \gets \text{true}$
    \For{$t = 1, \dots, S$}
      \If{$\mathit{warm}$} \Comment{warm-up, \Cref{sec:adaptive}}
        \State $v_t \gets \Call{FullStep}{x_t}$ \Comment{\cref{eq:loop}}
        \State \AlgAdd{$\Delta_t \gets h_N - h_0$ \Comment{conditional branch}}
        \State \AlgDel{$\mathit{warm} \gets t < w$} \Comment{$w = 0.2\,S$}
        \State \AlgAdd{$\mathit{warm} \gets t < w_{\max} \wedge (t < w_{\min} \vee r_t \ge \kappa\tau)$ \Comment{\cref{eq:gate}}}
        \State $x_{t+1} \gets x_t + \dd\, v_t$
        \State $b \gets t$, update $k$, $E \gets 0$
      \Else \Comment{cached phase, \Cref{sec:cached}}
        \State $E \gets E + k\, \|x_t - x_{t-1}\|_1 / \|v_b\|_1$ \Comment{\cref{eq:easy}}
        \If{$E \ge \tau$} \Comment{refresh at $s = t$}
          \State $v_t \gets \Call{FullStep}{x_t}$, \; $x_{t+1} \gets x_t + \dd\, v_t$
          \State \AlgAdd{$\delta \gets \dd\, \tfrac{L-1}{2}\, (v_t - v_b)$, \; $L = t - b$ \Comment{\cref{eq:corr}}}
          \State \AlgAdd{$x_{t+1} \gets x_{t+1} + \gamma\,\delta$ \ \textbf{if} $t \le 0.9\,S$ \Comment{\cref{eq:update}}}
          \State $b \gets t$, update $k$, $E \gets 0$
        \Else \Comment{skipped step}
          \State \AlgDel{$x_{t+1} \gets x_t + \dd\,(v_b + x_t - x_b)$} \Comment{residual reuse}
          \State \AlgAdd{$x_{t+1} \gets x_t + \dd\, v_b$ \Comment{velocity reuse}}
        \EndIf
      \EndIf
    \EndFor
    \State \Return $x_{S+1}$
  \end{algorithmic}
\end{algorithm}

%% file: main.bbl
\begin{thebibliography}{57}
\providecommand{\natexlab}[1]{#1}
\providecommand{\url}[1]{\texttt{#1}}
\expandafter\ifx\csname urlstyle\endcsname\relax
  \providecommand{\doi}[1]{doi: #1}\else
  \providecommand{\doi}{doi: \begingroup \urlstyle{rm}\Url}\fi

\bibitem[Bae et~al.(2025{\natexlab{a}})Bae, Fisch, Harutyunyan, Ji, Kim, and Schuster]{bae2025relaxed}
Sangmin Bae, Adam Fisch, Hrayr Harutyunyan, Ziwei Ji, Seungyeon Kim, and Tal Schuster.
\newblock Relaxed recursive transformers: Effective parameter sharing with layer-wise {LoRA}.
\newblock In \emph{ICLR}, 2025{\natexlab{a}}.

\bibitem[Bae et~al.(2025{\natexlab{b}})Bae, Kim, Bayat, Kim, Ha, Schuster, Fisch, Harutyunyan, Ji, Courville, et~al.]{bae2025mor}
Sangmin Bae, Yujin Kim, Reza Bayat, Sungnyun Kim, Jiyoun Ha, Tal Schuster, Adam Fisch, Hrayr Harutyunyan, Ziwei Ji, Aaron Courville, et~al.
\newblock Mixture-of-recursions: Learning dynamic recursive depths for adaptive token-level computation.
\newblock In \emph{NeurIPS}, 2025{\natexlab{b}}.

\bibitem[Bai and Melas-Kyriazi(2024)]{bai2024fpdm}
Xingjian Bai and Luke Melas-Kyriazi.
\newblock Fixed point diffusion models.
\newblock In \emph{CVPR}, 2024.

\bibitem[Balaji et~al.(2022)Balaji, Nah, Huang, Vahdat, et~al.]{balaji2022ediffi}
Yogesh Balaji, Seungjun Nah, Xun Huang, Arash Vahdat, et~al.
\newblock {eDiff-I}: Text-to-image diffusion models with an ensemble of expert denoisers.
\newblock \emph{arXiv preprint arXiv:2211.01324}, 2022.

\bibitem[{Black Forest Labs}(2024)]{flux2024}
{Black Forest Labs}.
\newblock {FLUX}.
\newblock \url{https://github.com/black-forest-labs/flux}, 2024.

\bibitem[Bu et~al.(2025)Bu, Ling, Zhou, Wang, Zang, Lin, and Wang]{bu2026dicache}
Jiazi Bu, Pengyang Ling, Yujie Zhou, Yibin Wang, Yuhang Zang, Dahua Lin, and Jiaqi Wang.
\newblock {DiCache}: Let diffusion model determine its own cache.
\newblock \emph{arXiv preprint arXiv:2508.17356}, 2025.

\bibitem[Cai et~al.(2025)Cai, Chen, Chen, Li, Long, Pan, et~al.]{cai2025hidream}
Qi Cai, Jingwen Chen, Yang Chen, Yehao Li, Fuchen Long, Yingwei Pan, et~al.
\newblock {HiDream-I1}: A high-efficient image generative foundation model with sparse diffusion transformer.
\newblock \emph{arXiv preprint arXiv:2505.22705}, 2025.

\bibitem[Chen et~al.(2024{\natexlab{a}})Chen, Yu, Ge, Yao, Xie, Wu, et~al.]{chen2024pixartalpha}
Junsong Chen, Jincheng Yu, Chongjian Ge, Lewei Yao, Enze Xie, Yue Wu, et~al.
\newblock {PixArt-$\alpha$}: Fast training of diffusion transformer for photorealistic text-to-image synthesis.
\newblock In \emph{ICLR}, 2024{\natexlab{a}}.

\bibitem[Chen et~al.(2024{\natexlab{b}})Chen, Shen, Ye, et~al.]{chen2024deltadit}
Pengtao Chen, Mingzhu Shen, Peng Ye, et~al.
\newblock {$\Delta$}-{DiT}: A training-free acceleration method tailored for diffusion transformers.
\newblock \emph{arXiv preprint arXiv:2406.01125}, 2024{\natexlab{b}}.

\bibitem[Chng et~al.(2026)Chng, Chen, Tong, Diao, Cai, Yang, Liu, Lu, Lin, and Huang]{chng2026looped}
Yong~Xien Chng, Tianyi Chen, Wenwen Tong, Haiwen Diao, Zhongang Cai, Lei Yang, Ziwei Liu, Lewei Lu, Dahua Lin, and Gao Huang.
\newblock Looped diffusion transformer.
\newblock \emph{arXiv preprint arXiv:2609.40305}, 2026.

\bibitem[Choi et~al.(2022)Choi, Lee, Shin, Kim, Kim, and Yoon]{choi2022p2}
Jooyoung Choi, Jungbeom Lee, Chaehun Shin, Sungwon Kim, Hyunwoo Kim, and Sungroh Yoon.
\newblock Perception prioritized training of diffusion models.
\newblock In \emph{CVPR}, 2022.

\bibitem[Dehghani et~al.(2019)Dehghani, Gouws, Vinyals, Uszkoreit, and Kaiser]{dehghani2019universal}
Mostafa Dehghani, Stephan Gouws, Oriol Vinyals, Jakob Uszkoreit, and {\L}ukasz Kaiser.
\newblock Universal transformers.
\newblock In \emph{ICLR}, 2019.

\bibitem[Esser et~al.(2024)Esser, Kulal, Blattmann, Entezari, et~al.]{esser2024sd3}
Patrick Esser, Sumith Kulal, Andreas Blattmann, Rahim Entezari, et~al.
\newblock Scaling rectified flow transformers for high-resolution image synthesis.
\newblock In \emph{ICML}, 2024.

\bibitem[Fang et~al.(2026)Fang, Yu, Duan, Huang, Bai, Cai, Wang, Liu, Liu, and Li]{fang2026prism}
Rongyao Fang, Aldrich Yu, Chengqi Duan, Linjiang Huang, Shuai Bai, Yuxuan Cai, Kun Wang, Si Liu, Xihui Liu, and Hongsheng Li.
\newblock {FLUX-Reason-6M} \& {PRISM-Bench}: A million-scale text-to-image reasoning dataset and comprehensive benchmark.
\newblock In \emph{ICLR}, 2026.

\bibitem[Gao et~al.(2025)Gao, Gong, Guo, Hou, Lai, Li, et~al.]{gao2025seedream3}
Yu Gao, Lixue Gong, Qiushan Guo, Xiaoxia Hou, Zhichao Lai, Fanshi Li, et~al.
\newblock {Seedream} 3.0 technical report.
\newblock \emph{arXiv preprint arXiv:2504.11346}, 2025.

\bibitem[Geiping et~al.(2025)Geiping, McLeish, Jain, Kirchenbauer, Singh, Bartoldson, Kailkhura, Bhatele, and Goldstein]{geiping2025recurrent}
Jonas Geiping, Sean McLeish, Neel Jain, John Kirchenbauer, Siddharth Singh, Brian Bartoldson, Bhavya Kailkhura, Abhinav Bhatele, and Tom Goldstein.
\newblock Scaling up test-time compute with latent reasoning: A recurrent depth approach.
\newblock In \emph{NeurIPS}, 2025.

\bibitem[Ghosh et~al.(2023)Ghosh, Hajishirzi, and Schmidt]{ghosh2023geneval}
Dhruba Ghosh, Hannaneh Hajishirzi, and Ludwig Schmidt.
\newblock {GenEval}: An object-focused framework for evaluating text-to-image alignment.
\newblock In \emph{NeurIPS}, 2023.

\bibitem[Giannou et~al.(2023)Giannou, Rajput, Sohn, Lee, Lee, and Papailiopoulos]{giannou2023looped}
Angeliki Giannou, Shashank Rajput, Jy-yong Sohn, Kangwook Lee, Jason~D. Lee, and Dimitris Papailiopoulos.
\newblock Looped transformers as programmable computers.
\newblock In \emph{ICML}, 2023.

\bibitem[Goyal et~al.(2026)Goyal, Agrawal, Anil, Jain, Paul, and Kusupati]{goyal2026elt}
Sahil Goyal, Swayam Agrawal, Gautham~Govind Anil, Prateek Jain, Sujoy Paul, and Aditya Kusupati.
\newblock {ELT}: Elastic looped transformers for visual generation.
\newblock \emph{arXiv preprint arXiv:2604.09168}, 2026.

\bibitem[Graves(2016)]{graves2016act}
Alex Graves.
\newblock Adaptive computation time for recurrent neural networks.
\newblock \emph{arXiv preprint arXiv:1603.08983}, 2016.

\bibitem[Hertz et~al.(2023)Hertz, Mokady, Tenenbaum, Aberman, Pritch, and Cohen-Or]{hertz2023p2p}
Amir Hertz, Ron Mokady, Jay Tenenbaum, Kfir Aberman, Yael Pritch, and Daniel Cohen-Or.
\newblock Prompt-to-prompt image editing with cross-attention control.
\newblock In \emph{ICLR}, 2023.

\bibitem[Ho and Salimans(2022)]{ho2022cfg}
Jonathan Ho and Tim Salimans.
\newblock Classifier-free diffusion guidance.
\newblock \emph{arXiv preprint arXiv:2207.12598}, 2022.

\bibitem[Hu et~al.(2024)Hu, Wang, Fang, Fu, Cheng, and Yu]{hu2024ella}
Xiwei Hu, Rui Wang, Yixiao Fang, Bin Fu, Pei Cheng, and Gang Yu.
\newblock {ELLA}: Equip diffusion models with {LLM} for enhanced semantic alignment.
\newblock \emph{arXiv preprint arXiv:2403.05135}, 2024.

\bibitem[Huang et~al.(2023)Huang, Sun, Xie, Li, and Liu]{huang2023t2icompbench}
Kaiyi Huang, Kaiyue Sun, Enze Xie, Zhenguo Li, and Xihui Liu.
\newblock {T2I-CompBench}: A comprehensive benchmark for open-world compositional text-to-image generation.
\newblock In \emph{NeurIPS}, 2023.

\bibitem[Jabri et~al.(2023)Jabri, Fleet, and Chen]{jabri2023rin}
Allan Jabri, David~J. Fleet, and Ting Chen.
\newblock Scalable adaptive computation for iterative generation.
\newblock In \emph{ICML}, 2023.

\bibitem[Lan et~al.(2020)Lan, Chen, Goodman, Gimpel, Sharma, and Soricut]{lan2020albert}
Zhenzhong Lan, Mingda Chen, Sebastian Goodman, Kevin Gimpel, Piyush Sharma, and Radu Soricut.
\newblock {ALBERT}: A lite {BERT} for self-supervised learning of language representations.
\newblock In \emph{ICLR}, 2020.

\bibitem[Lee et~al.(2026)Lee, Hong, Kim, Lee, Park, and Park]{lee2026loopmdm}
Sanghyun Lee, Chunsan Hong, Seungryong Kim, Jonghyun Lee, Jongho Park, and Dongmin Park.
\newblock Looped diffusion language models.
\newblock \emph{arXiv preprint arXiv:2605.26106}, 2026.

\bibitem[Li et~al.(2026)Li, Wang, Hu, Huang, Chen, Ou, Tao, Wan, Qi, and Feng]{li2026corebench}
Ouxiang Li, Yuan Wang, Xinting Hu, Huijuan Huang, Rui Chen, Jiarong Ou, Xin Tao, Pengfei Wan, Xiaojuan Qi, and Fuli Feng.
\newblock Easier painting than thinking: Can text-to-image models set the stage, but not direct the play?
\newblock In \emph{ICLR}, 2026.

\bibitem[Li et~al.(2023)Li, Liu, Lian, Yang, Dong, Kang, Zhang, and Keutzer]{li2023qdiffusion}
Xiuyu Li, Yijiang Liu, Long Lian, Huanrui Yang, Zhen Dong, Daniel Kang, Shanghang Zhang, and Kurt Keutzer.
\newblock {Q-Diffusion}: Quantizing diffusion models.
\newblock In \emph{ICCV}, 2023.

\bibitem[Lipman et~al.(2023)Lipman, Chen, Ben-Hamu, Nickel, and Le]{lipman2023flow}
Yaron Lipman, Ricky T.~Q. Chen, Heli Ben-Hamu, Maximilian Nickel, and Matt Le.
\newblock Flow matching for generative modeling.
\newblock In \emph{ICLR}, 2023.

\bibitem[Liu et~al.(2025{\natexlab{a}})Liu, Zhang, Wang, et~al.]{liu2025teacache}
Feng Liu, Shiwei Zhang, Xiaofeng Wang, et~al.
\newblock Timestep embedding tells: It's time to cache for video diffusion model.
\newblock In \emph{CVPR}, 2025{\natexlab{a}}.

\bibitem[Liu et~al.(2025{\natexlab{b}})Liu, Zou, et~al.]{liu2025taylorseer}
Jiacheng Liu, Chang Zou, et~al.
\newblock From reusing to forecasting: Accelerating diffusion models with {TaylorSeers}.
\newblock In \emph{ICCV}, 2025{\natexlab{b}}.

\bibitem[Liu et~al.(2023)Liu, Gong, and Liu]{liu2023rectified}
Xingchao Liu, Chengyue Gong, and Qiang Liu.
\newblock Flow straight and fast: Learning to generate and transfer data with rectified flow.
\newblock In \emph{ICLR}, 2023.

\bibitem[Ma et~al.(2024{\natexlab{a}})Ma, Fang, Mi, and Wang]{ma2024l2c}
Xinyin Ma, Gongfan Fang, Michael~Bi Mi, and Xinchao Wang.
\newblock Learning-to-cache: Accelerating diffusion transformer via layer caching.
\newblock In \emph{NeurIPS}, 2024{\natexlab{a}}.

\bibitem[Ma et~al.(2024{\natexlab{b}})Ma, Fang, and Wang]{ma2024deepcache}
Xinyin Ma, Gongfan Fang, and Xinchao Wang.
\newblock {DeepCache}: Accelerating diffusion models for free.
\newblock In \emph{CVPR}, 2024{\natexlab{b}}.

\bibitem[Ma et~al.(2025)Ma, Wei, et~al.]{ma2025magcache}
Zehong Ma, Longhui Wei, et~al.
\newblock {MagCache}: Fast video generation with magnitude-aware cache.
\newblock \emph{arXiv preprint arXiv:2506.09045}, 2025.

\bibitem[Peebles and Xie(2023)]{peebles2023dit}
William Peebles and Saining Xie.
\newblock Scalable diffusion models with transformers.
\newblock In \emph{ICCV}, 2023.

\bibitem[Saharia et~al.(2022)Saharia, Chan, Saxena, Li, et~al.]{saharia2022imagen}
Chitwan Saharia, William Chan, Saurabh Saxena, Lala Li, et~al.
\newblock Photorealistic text-to-image diffusion models with deep language understanding.
\newblock In \emph{NeurIPS}, 2022.

\bibitem[Salimans and Ho(2022)]{salimans2022progressive}
Tim Salimans and Jonathan Ho.
\newblock Progressive distillation for fast sampling of diffusion models.
\newblock In \emph{ICLR}, 2022.

\bibitem[Saunshi et~al.(2025)Saunshi, Dikkala, Li, Kumar, and Reddi]{saunshi2025reasoning}
Nikunj Saunshi, Nishanth Dikkala, Zhiyuan Li, Sanjiv Kumar, and Sashank~J. Reddi.
\newblock Reasoning with latent thoughts: On the power of looped transformers.
\newblock In \emph{ICLR}, 2025.

\bibitem[Selvaraju et~al.(2024)Selvaraju, Ding, Chen, Zharkov, and Liang]{selvaraju2024fora}
Pratheba Selvaraju, Tianyu Ding, Tianyi Chen, Ilya Zharkov, and Luming Liang.
\newblock {FORA}: Fast-forward caching in diffusion transformer acceleration.
\newblock \emph{arXiv preprint arXiv:2407.01425}, 2024.

\bibitem[Song et~al.(2023)Song, Dhariwal, Chen, and Sutskever]{song2023consistency}
Yang Song, Prafulla Dhariwal, Mark Chen, and Ilya Sutskever.
\newblock Consistency models.
\newblock In \emph{ICML}, 2023.

\bibitem[Team(2026)]{qwen35blog}
Qwen Team.
\newblock Qwen3.5: Towards native multimodal agents.
\newblock \url{https://qwen.ai/blog?id=qwen3.5}, 2026.

\bibitem[Wang et~al.(2004)Wang, Bovik, Sheikh, and Simoncelli]{wang2004ssim}
Zhou Wang, Alan~C. Bovik, Hamid~R. Sheikh, and Eero~P. Simoncelli.
\newblock Image quality assessment: From error visibility to structural similarity.
\newblock \emph{IEEE TIP}, 13\penalty0 (4):\penalty0 600--612, 2004.

\bibitem[Wang et~al.(2026)Wang, Hu, Wang, Xiong, Zhang, and Chu]{wang2026spatialgeneval}
Zengbin Wang, Xuecai Hu, Yong Wang, Feng Xiong, Man Zhang, and Xiangxiang Chu.
\newblock Everything in its place: Benchmarking spatial intelligence of text-to-image models.
\newblock \emph{arXiv preprint arXiv:2601.20354}, 2026.

\bibitem[Wei et~al.(2025)Wei, Zhang, Wang, Wei, Guo, Li, and Zhang]{wei2025tiif}
Xinyu Wei, Jinrui Zhang, Zeqing Wang, Hongyang Wei, Zhen Guo, Bairui Li, and Lei Zhang.
\newblock {TIIF-Bench}: How does your {T2I} model follow your instructions?
\newblock \emph{arXiv preprint arXiv:2506.02161}, 2025.

\bibitem[Wei et~al.(2026)Wei, Diao, Chen, Cheng, Qian, Yu, Xiao, Lin, and Du]{wei2025mixcache}
Yuanxin Wei, Lansong Diao, Bujiao Chen, Shenggan Cheng, Zhengping Qian, Wenyuan Yu, Nong Xiao, Wei Lin, and Jiangsu Du.
\newblock Adaptive hybrid caching for efficient text-to-video diffusion model acceleration.
\newblock \emph{arXiv preprint arXiv:2508.12691}, 2026.

\bibitem[Wimbauer et~al.(2024)Wimbauer, Wu, Schoenfeld, et~al.]{wimbauer2024blockcache}
Felix Wimbauer, Bichen Wu, Edgar Schoenfeld, et~al.
\newblock Cache me if you can: Accelerating diffusion models through block caching.
\newblock In \emph{CVPR}, 2024.

\bibitem[Wu et~al.(2025)Wu, Li, Zhou, Lin, Gao, Yan, et~al.]{wu2025qwenimage}
Chenfei Wu, Jiahao Li, Jingren Zhou, Junyang Lin, Kaiyuan Gao, Kun Yan, et~al.
\newblock {Qwen-Image} technical report.
\newblock \emph{arXiv preprint arXiv:2508.02324}, 2025.

\bibitem[Wu et~al.(2023)Wu, Hao, Sun, et~al.]{wu2023hpsv2}
Xiaoshi Wu, Yiming Hao, Keqiang Sun, et~al.
\newblock Human preference score v2: A solid benchmark for evaluating human preferences of text-to-image synthesis.
\newblock \emph{arXiv preprint arXiv:2306.09341}, 2023.

\bibitem[Xie et~al.(2025)Xie, Chen, Chen, Cai, Tang, Lin, et~al.]{xie2025sana}
Enze Xie, Junsong Chen, Junyu Chen, Han Cai, Haotian Tang, Yujun Lin, et~al.
\newblock {SANA}: Efficient high-resolution text-to-image synthesis with linear diffusion transformers.
\newblock In \emph{ICLR}, 2025.

\bibitem[Xu et~al.(2023)Xu, Liu, Wu, et~al.]{xu2023imagereward}
Jiazheng Xu, Xiao Liu, Yuchen Wu, et~al.
\newblock {ImageReward}: Learning and evaluating human preferences for text-to-image generation.
\newblock In \emph{NeurIPS}, 2023.

\bibitem[Yang et~al.(2024)Yang, Lee, Nowak, and Papailiopoulos]{yang2024looped}
Liu Yang, Kangwook Lee, Robert Nowak, and Dimitris Papailiopoulos.
\newblock Looped transformers are better at learning learning algorithms.
\newblock In \emph{ICLR}, 2024.

\bibitem[{Z-Image Team}(2025)]{zimage2025}
{Z-Image Team}.
\newblock {Z-Image}: An efficient image generation foundation model with single-stream diffusion transformer.
\newblock \emph{arXiv preprint arXiv:2511.22699}, 2025.

\bibitem[Zhang et~al.(2018)Zhang, Isola, Efros, Shechtman, and Wang]{zhang2018lpips}
Richard Zhang, Phillip Isola, Alexei~A. Efros, Eli Shechtman, and Oliver Wang.
\newblock The unreasonable effectiveness of deep features as a perceptual metric.
\newblock In \emph{CVPR}, 2018.

\bibitem[Zhou et~al.(2025)Zhou, Liang, Chen, Feng, Chen, Lin, Ding, Tan, Zhao, and Bai]{zhou2025easycache}
Xin Zhou, Dingkang Liang, Kaijin Chen, Tianrui Feng, Xiwu Chen, Hongkai Lin, Yikang Ding, Feiyang Tan, Hengshuang Zhao, and Xiang Bai.
\newblock Less is enough: Training-free video diffusion acceleration via runtime-adaptive caching.
\newblock \emph{arXiv preprint arXiv:2507.02860}, 2025.

\bibitem[Zou et~al.(2025)Zou, Liu, et~al.]{zou2025toca}
Chang Zou, Xuyang Liu, et~al.
\newblock Accelerating diffusion transformers with token-wise feature caching.
\newblock In \emph{ICLR}, 2025.

\end{thebibliography}
